\documentclass[11pt]{article}

\usepackage[preprint]{acl}

\usepackage{times}
\usepackage{latexsym}

\usepackage[T1]{fontenc}

\usepackage[utf8]{inputenc}

\usepackage{microtype}

\usepackage{inconsolata}

\usepackage{graphicx}

\usepackage{amsmath,amssymb}
\usepackage{booktabs}
\usepackage{xcolor}
\usepackage{colortbl}
\usepackage{multirow}
\definecolor{bmInk}{HTML}{293548}
\definecolor{bmMuted}{HTML}{738095}
\definecolor{bmRule}{HTML}{DFE5ED}
\definecolor{bmBelief}{HTML}{287F83}
\definecolor{bmSkill}{HTML}{6957A5}
\definecolor{bmAction}{HTML}{A46746}
\definecolor{bmBaseline}{HTML}{607AA4}
\definecolor{bmNeutral}{HTML}{C9D1DB}

\definecolor{avgbg}{HTML}{E8EEF5}
\definecolor{envbg}{HTML}{D5DEE9}
\usepackage{algorithm}
\usepackage{algpseudocode}
\usepackage{enumitem}
\usepackage{placeins}
\usepackage{mdframed}
\usepackage{needspace}
\definecolor{prompthead}{HTML}{E9EBEF}
\mdfdefinestyle{promptstyle}{linewidth=0.5pt,linecolor=black!55,backgroundcolor=white,
  innerleftmargin=0pt,innerrightmargin=0pt,innertopmargin=0pt,innerbottommargin=5pt,
  skipabove=7pt,skipbelow=6pt,nobreak=false,splittopskip=10pt,splitbottomskip=6pt}
\newcommand{\boxhead}[1]{\noindent\colorbox{prompthead}{\parbox{\dimexpr\linewidth-2\fboxsep\relax}{\small\bfseries\hspace{3pt}#1}}\par\nobreak\nointerlineskip
  \noindent\rule{\linewidth}{0.5pt}\par\nobreak\vspace{5pt}}
\newenvironment{promptbox}[1]{\begin{mdframed}[style=promptstyle,nobreak=true]\nolinenumbers\setlength{\parskip}{0pt}\setlength{\parindent}{0pt}%
  \boxhead{#1}\setlength{\parskip}{3pt}%
  \scriptsize\ttfamily\raggedright\leftskip=6pt\rightskip=6pt plus 1fil\relax}{\end{mdframed}}

\newcommand{\promptpart}[1]{\par\vspace{2pt}{\rmfamily\itshape\small [#1]}\par\vspace{1pt}}



\usepackage{tikz}
\usetikzlibrary{arrows.meta,positioning,fit,calc}

\newcommand{\bmem}{\textsc{B-Mem}}
\DeclareRobustCommand{\modelname}[1]{{\mdseries\ttfamily\hyphenchar\font=45\relax #1}}

\title{\bmem{}: Belief-Grounded Procedural Knowledge Use for LLM Agents}

\author{
  \textbf{Minsung Kim\textsuperscript{1}},
  \textbf{Nakyeong Yang\textsuperscript{2}},
  \textbf{Kang-il Lee\textsuperscript{3}},
  \textbf{Seunghyun Yoon\textsuperscript{4}},
\\
  \textbf{Minbeom Kim\textsuperscript{5 \textdagger}},
  \textbf{Kyomin Jung\textsuperscript{1 \textdagger}}
\\
\\
  \mdseries\textsuperscript{1}Seoul National University,
  \textsuperscript{2}MPI-SWS,
  \textsuperscript{3}KAIST,
  \textsuperscript{4}Adobe Research,
  \textsuperscript{5}SK hynix Inc.
\\
  \mdseries\normalsize\texttt{\{kms0805, kjung\}@snu.ac.kr}, \mdseries\normalsize\texttt{research@minbeom.kim}
}

\begin{document}
\maketitle
\begingroup\renewcommand\thefootnote{\textdagger}\footnotetext{Co-corresponding authors.}\endgroup

\begin{abstract}
LLM agents can act more reliably and efficiently by reusing procedural knowledge from past experience or expert demonstrations.
This knowledge is distilled into \textit{skills} and retrieved at inference time to guide task execution.
However, directly adding retrieved skills to the context, as in conventional RAG, can lead agents to follow unnecessary or infeasible procedures.
We introduce \bmem{}, to our knowledge the first framework that grounds skill use in an explicit belief state.
\bmem{} maintains a natural-language belief about the environment and task progress, inferred from past actions and observations, and uses it to assess each retrieved skill's applicability and utility and to adapt its useful content into execution guidance.
As an inference framework, \bmem{} achieves the highest success rates among the compared methods on ALFWorld and WebShop while using the fewest environment steps on average.
When used to train agents through reinforcement learning, \bmem{} achieves state-of-the-art performance, reaching an average success rate of 98.8\% on ALFWorld and a score of 90.3 on WebShop.
Integrated into a production-grade CLI agent, \bmem{} also improves performance on SkillsBench with skills retrieved in the wild.
These findings suggest that grounding skill adaptation in an explicit belief state enables agents to use skills more reliably.\footnote{Code is available at \url{https://github.com/kms0805/B-Mem}.}

\end{abstract}

\section{Introduction}

\begin{figure*}[t]
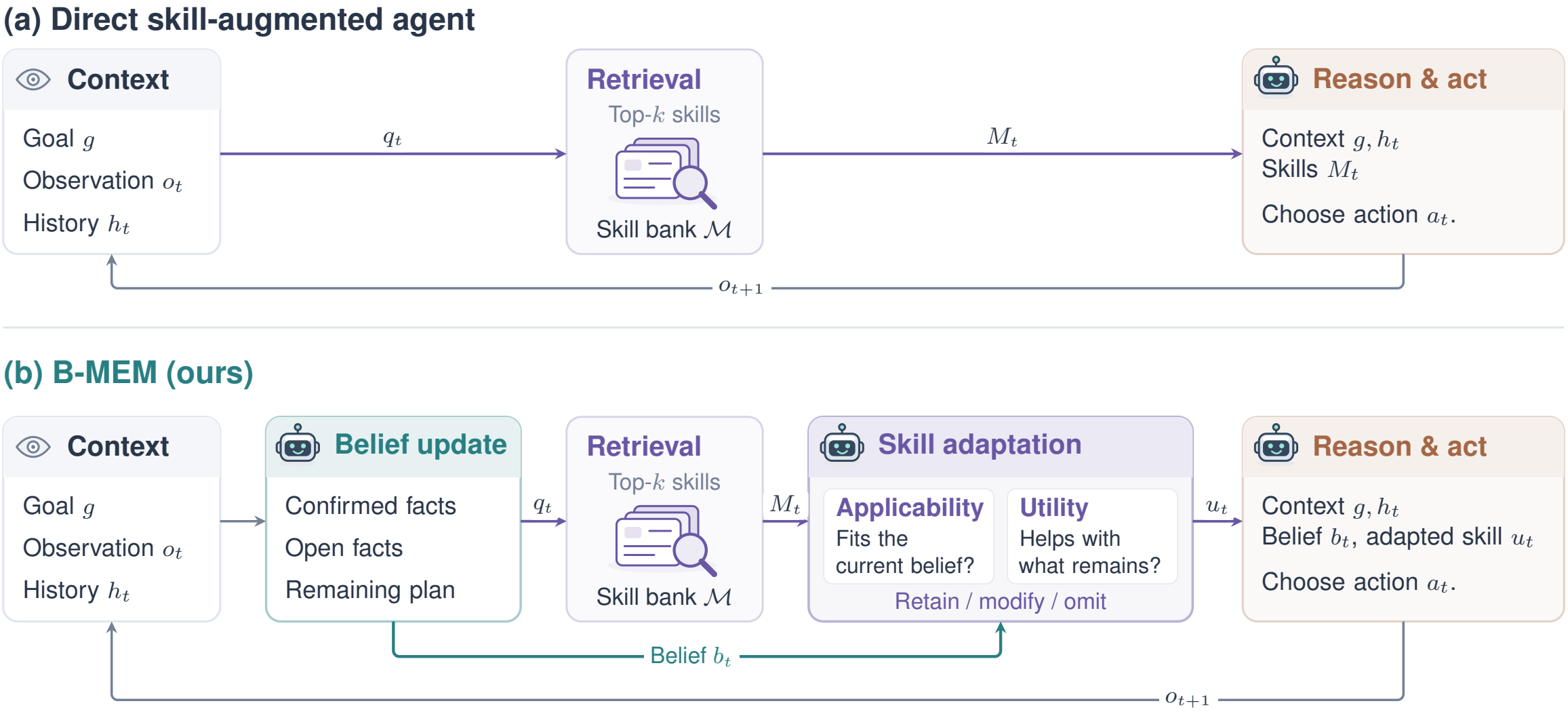

  \centering
  \resizebox{\textwidth}{!}{\begingroup
\input{figures/icons}%
\input{figures/palette}%
\colorlet{metInk}{bmInk}\colorlet{metMuted}{bmMuted}\colorlet{metRule}{bmRule}%
\colorlet{metBelief}{bmBelief}\colorlet{metMemory}{bmSkill}\colorlet{metAction}{bmAction}%
\begin{tikzpicture}[
  x=1cm,y=1cm,text=metInk,
  font=\sffamily\fontsize{8.3}{10.2}\selectfont,
  flow/.style={-{Stealth[length=4pt,width=3.8pt]},draw=metMuted,line width=0.8pt,rounded corners=2pt},
  belief flow/.style={flow,draw=metBelief,line width=1pt},
  memory flow/.style={flow,draw=metMemory,line width=0.9pt},
  lab/.style={fill=white,inner sep=2pt,font=\sffamily\fontsize{7.7}{9.5}\selectfont},
  title/.style={anchor=west,inner sep=0pt,font=\sffamily\bfseries\fontsize{10.6}{12.6}\selectfont},
  heading/.style={anchor=west,inner sep=0pt,font=\sffamily\bfseries\fontsize{9.4}{11.4}\selectfont},
  body/.style={anchor=north west,inner sep=0pt,align=left,
    font={\sffamily\fontsize{8.3}{10.4}\selectfont\hyphenpenalty=10000}}
]
\useasboundingbox (-0.04,-0.22) rectangle (18.74,8.45);

\node[title] at (0,8.18) {(a) Direct skill-augmented agent};
\draw[draw=metRule,line width=0.7pt] (0,4.52) -- (18.7,4.52);
\node[title,text=metBelief] at (0,3.95) {(b) B-MEM (ours)};

\foreach \dy in {0,4.4} {
\begin{scope}[yshift={\dy cm}]
  \draw[draw=metRule,fill=white,rounded corners=5pt,line width=0.7pt]
    (0,1) rectangle (2.6,3.45);
  \begin{scope}
  \clip[rounded corners=5pt] (0,1) rectangle (2.6,3.45);
  \fill[metRule!35] (0,2.73) rectangle (2.6,3.45);
  \end{scope}
  \bmemicon{eye}{0.36}{3.09}{metMuted}{0.66}
  \node[heading] at (0.76,3.10) {Context};
  \node[body,text width=2.15cm] at (0.23,2.51)
    {Goal $g$\\[4pt]Observation $o_t$\\[4pt]History $h_t$};

  \draw[draw=metMemory!25,fill=metMemory!3,rounded corners=5pt,line width=0.7pt]
    (6.75,1) rectangle (9.1,3.45);
  \node[heading,text=metMemory] at (6.98,3.10) {Retrieval};
  \node[font=\sffamily\fontsize{7.7}{9.5}\selectfont,text=metMuted]
    at (7.925,2.65) {Top-$k$ skills};
  \bmemicon{library}{7.895}{1.94}{metMemory}{0.96}
  \node[font=\sffamily\fontsize{8}{10}\selectfont] at (7.925,1.30) {Skill bank $\mathcal M$};

  \draw[draw=metAction!30,fill=metAction!4,rounded corners=5pt,line width=0.7pt]
    (14.85,1) rectangle (18.7,3.45);
  \begin{scope}
  \clip[rounded corners=5pt] (14.85,1) rectangle (18.7,3.45);
  \fill[metAction!10] (14.85,2.73) rectangle (18.7,3.45);
  \end{scope}
  \bmemicon{robot}{15.25}{3.09}{metInk}{0.79}
  \node[heading,text=metAction] at (15.68,3.10) {Reason \& act};
\end{scope}
}

\node[body,text width=3.45cm] at (15.07,6.91)
  {Context $g,h_t$\\Skills $M_t$\\[5pt]Choose action $a_t$.};
\draw[memory flow] (2.6,6.60) -- node[lab,above] {$q_t$} (6.75,6.60);
\draw[memory flow] (9.1,6.60) -- node[lab,above] {$M_t$} (14.85,6.60);
\draw[flow] (16.775,5.4) -- (16.775,4.99) -- (1.3,4.99) -- (1.3,5.4);
\node[lab] at (8.85,4.99) {$o_{t+1}$};

\draw[draw=metBelief!40,fill=white,rounded corners=5pt,line width=0.8pt]
  (3.15,1) rectangle (6.2,3.45);
\begin{scope}
\clip[rounded corners=5pt] (3.15,1) rectangle (6.2,3.45);
\fill[metBelief!11] (3.15,2.73) rectangle (6.2,3.45);
\end{scope}
\bmemicon{robot}{3.53}{3.09}{metInk}{0.79}
\node[heading,text=metBelief] at (3.96,3.10) {Belief update};
\node[body,text width=2.61cm] at (3.37,2.51)
  {Confirmed facts\\[4pt]Open facts\\[4pt]Remaining plan};

\draw[draw=metMemory!45,fill=metMemory!5,rounded corners=5pt,line width=0.85pt]
  (9.65,1) rectangle (14.25,3.45);
\begin{scope}
\clip[rounded corners=5pt] (9.65,1) rectangle (14.25,3.45);
\fill[metMemory!13] (9.65,2.73) rectangle (14.25,3.45);
\end{scope}
\bmemicon{robot}{10.05}{3.09}{metInk}{0.79}
\node[heading,text=metMemory] at (10.48,3.10) {Skill adaptation};
\draw[draw=metMemory!14,fill=white,rounded corners=3pt] (9.83,1.45) rectangle (11.87,2.59);
\draw[draw=metMemory!14,fill=white,rounded corners=3pt] (12.03,1.45) rectangle (14.07,2.59);
\node[anchor=west,inner sep=0pt,font=\sffamily\bfseries\fontsize{8.5}{10.2}\selectfont,text=metMemory]
  at (9.97,2.34) {Applicability};
\node[anchor=west,inner sep=0pt,font=\sffamily\bfseries\fontsize{8.5}{10.2}\selectfont,text=metMemory]
  at (12.17,2.34) {Utility};
\node[body,text width=1.78cm,font=\sffamily\fontsize{7.4}{9.2}\selectfont]
  at (9.97,2.10) {Fits the\\current belief?};
\node[body,text width=1.78cm,font=\sffamily\fontsize{7.4}{9.2}\selectfont]
  at (12.17,2.10) {Helps with\\what remains?};
\node[text=metMemory,font=\sffamily\fontsize{7.7}{9.5}\selectfont]
  at (11.95,1.22) {Retain / modify / omit};

\node[body,text width=3.45cm] at (15.07,2.51)
  {Context $g,h_t$\\Belief $b_t$, adapted skill $u_t$\\[5pt]Choose action $a_t$.};
\draw[flow] (2.6,2.2) -- (3.15,2.2);
\draw[memory flow] (6.2,2.2) -- node[lab,above] {$q_t$} (6.75,2.2);
\draw[memory flow] (9.1,2.2) -- node[lab,above] {$M_t$} (9.65,2.2);
\draw[memory flow] (14.25,2.2) -- node[lab,above] {$u_t$} (14.85,2.2);

\draw[belief flow] (4.675,1) -- (4.675,0.58) -- (11.95,0.58) -- (11.95,1);
\node[lab,text=metBelief] at (8.25,0.58) {Belief $b_t$};
\draw[flow] (16.775,1) -- (16.775,0.06) -- (1.3,0.06) -- (1.3,1);
\node[lab] at (14.2,0.06) {$o_{t+1}$};
\end{tikzpicture}
\endgroup}
\caption{\textbf{Belief-grounded procedural knowledge use.}
(a) A direct skill-augmented agent passes retrieved skills to the policy without explicit skill adaptation.
(b) \bmem{} updates a natural-language belief state from the agent's actions and observations and evaluates retrieved skills from two perspectives.
It assesses their \textbf{applicability} under current constraints and their \textbf{utility} for the remaining task objectives, then adapts them into execution guidance for the policy.
A single model $\pi_\theta$ performs belief updating, skill adaptation, and action selection.}
  \label{fig:method}
\end{figure*}

Large language model (LLM) agents perform a wide range of multi-step tasks through interaction with their environments \citep{yao2022react,shridhar2020alfworld,yao2022webshop,xi2025agentgym}. Across related tasks, recurring procedures and failure modes create opportunities to reuse lessons from prior interactions and avoid repeated trial and error. Recent approaches capture these lessons by extracting procedural knowledge from execution trajectories or expert demonstrations and storing it in external memory \citep{zhao2024expel, ouyang2026reasoningbank, shi2026skill1, xia2026skillrl, min2026reflectcap}. This procedural knowledge is organized into \emph{skills}, which agents retrieve when performing similar tasks and incorporate into the model's context \citep{su2026skill}.

However, using procedural knowledge introduces an additional challenge beyond retrieving factual knowledge in conventional retrieval-augmented generation (RAG) \citep{lewis2020retrieval}. Agents must critically assess not only whether retrieved information is relevant, but also whether the procedures it prescribes are appropriate under current conditions \citep{lin2026not,wang2026not}. The suitability of a procedure depends on constraints and task progress revealed through interaction. Retrieved procedures may prescribe actions that are infeasible or steps that are no longer necessary. Yet most existing skill-augmented agents simply insert retrieved skills into the model's context \citep{kang2026skillret,zheng2026skillrouter,su2026skill,jiang2026skillreason}. As a result, LLM agents may over-apply task-relevant procedures in their context even when those procedures are infeasible or unnecessary in the current situation, leading to unreliable task execution \citep{tank2026regression,wang2026not}.

In this paper, we hypothesize that skill adaptation can be more effective when grounded in an explicit \emph{belief state}, which represents the agent's current estimate of the environment and task progress based on prior actions and observations.
Prior work on LLM agents has shown that explicitly maintaining a natural-language belief state, rather than leaving state estimation implicit in the policy, improves decision-making in partially observable environments \citep{jiang2026pabu, lidayan2025abbel, kim2025reflact}.
We extend this principle to skill adaptation, where agents must determine whether retrieved procedures are compatible with observed constraints and useful for objectives that remain unmet.
Rather than relying on the policy to implicitly reconcile retrieved skills with its interaction history, we make both state estimation and skill adaptation explicit, using the belief state to adapt retrieved skills into guidance suited to the agent's current situation.

To this end, we introduce \bmem{}, a framework for belief-grounded procedural knowledge use, whose overall process is illustrated in Figure~\ref{fig:method}.
\bmem{} explicitly maintains and updates a natural-language belief state of the environment and task progress based on the agent's actions and observations.
Upon retrieving a skill, it evaluates the skill from two perspectives.
First, it assesses \emph{applicability} by checking whether the current belief state supports the procedure's preconditions and whether its prescribed actions are compatible with observed constraints.
Second, it assesses \emph{utility} by considering how the procedure and its associated knowledge could contribute to the remaining task objectives.
Guided by these assessments, \bmem{} selectively incorporates and adapts the retrieved skill into execution guidance for subsequent action selection.

We evaluate \bmem{} on embodied and web-shopping tasks with proprietary and open-weight LLMs.
Our experiments show that, as an inference framework, \bmem{} improves task performance and execution efficiency over skill-augmented baselines that do not explicitly adapt skills based on belief states.
We further investigate \bmem{} as a foundation for reinforcement learning on agentic tasks, motivated by the hypothesis that reliable skill use helps the agent learn the task environment more effectively and sample-efficiently.
With reinforcement learning, \bmem{} achieves state-of-the-art performance, reaching an average success rate of 98.8\% on ALFWorld and a score of 90.3 on WebShop, supporting its value as a framework for not only inference but also training.
We also observe that the agent progressively relies less on skill retrieval while maintaining high success rates, suggesting that it gradually internalizes skill knowledge into its model parameters.
Finally, we apply \bmem{} to a production-grade CLI agent \citep{openai2025codex} with skills retrieved in the wild \citep{liu2026well} and show that its benefits extend to practical scenarios.

\section{Related Work}

\paragraph{LLMs as decision-making agents.}
LLM agents interleave reasoning with actions and use environment feedback to revise their decisions \citep{yao2022react} in interactive environments \citep{shridhar2020alfworld,yao2022webshop}.
A central challenge is \textit{partial observability} \citep{kaelbling1998planning,smallwood1973optimal}.
The information needed for a decision is distributed across past observations and actions rather than available in a single observation.
Recent work therefore has agents maintain an explicit \textit{belief state}, a natural-language summary of their interactions that describes the estimated state, task progress, and remaining uncertainty \citep{kim2025reflact,lidayan2025abbel,jiang2026pabu,singh2026agent}, which improves task performance and execution efficiency.
These works use the belief to select actions or to compress the context.
We further use it to decide how retrieved procedural knowledge should be applied.

\paragraph{Skill-augmented agents.}
LLM agents increasingly draw on external memory to reuse experience accumulated across tasks and sessions, supporting continual improvement and more reliable task execution \citep{zhao2024expel,chhikara2025mem0,ouyang2026reasoningbank,xia2026skillrl,shi2026skill1}.
Reusable procedural knowledge is organized into \emph{skills}, which agents retrieve and incorporate into the model's context as guidance for task execution.
Research on skill retrieval further investigates how to select skills relevant to a given task \citep{kang2026skillret,zheng2026skillrouter}.
However, even task-relevant procedures may become infeasible or unnecessary as environmental constraints and task progress are revealed through interaction.
Recent analyses report that when retrieved skills are inserted into the context as they are, agents tend to over-apply them, taking unnecessary or infeasible actions and showing unstable performance \citep{tank2026regression,lin2026not,wang2026not,hu2026continual}.
Some approaches refine or reconstruct retrieved skills based on the task and recent observations \citep{wei2025evo,wu2026memharness}, but do not explicitly condition this adaptation on a maintained belief state.
Our work distinguishes a skill's relevance to the task from its applicability under current constraints and its utility for the remaining objectives, and grounds both judgments in the agent's explicit belief state.
\section{Method}
\label{sec:method}

We first present the problem setup, then introduce the \bmem{} framework, and finally describe how agents are trained with \bmem{} through reinforcement learning.

\subsection{Problem Setup}
\label{sec:setup}

We formulate the skill-augmented agent learning problem as a finite-horizon partially observable Markov decision process (POMDP) \citep{smallwood1973optimal,kaelbling1998planning}.
For a given task goal $g$, the POMDP is defined by $(\mathcal{S},\mathcal{A},\mathcal{O},P,\Omega,r_g,H)$.
Here, $\mathcal{S}$, $\mathcal{A}$, and $\mathcal{O}$ denote the state, environment-action, and observation spaces, respectively.
The transition distribution is $P(s'\mid s,a)$, and the observation distribution is $\Omega(o\mid s)$.
The task reward for goal $g$ is $r_g$, and $H$ is the maximum number of environment actions.
At step $t$, the agent receives an observation $o_t\sim\Omega(\cdot\mid s_t)$ without observing the latent state $s_t\in\mathcal{S}$.
It then selects an action $a_t\in\mathcal{A}$, yielding $s_{t+1}\sim P(\cdot\mid s_t,a_t)$.
The objective is to complete the goal within the action horizon.

The agent uses a language model $\pi_\theta$ to generate its responses.
Its available context $h_t$ contains the current observation and retained records of prior observations, actions, and reasoning.
The agent also has access to an external skill bank $\mathcal{M}$, where each skill consists of a name, a description, and content encoding procedural knowledge.
Given a query $q$, a retriever $\mathrm{Ret}_k(q;\mathcal{M})$ returns the top-$k$ skills.

\begin{figure*}[t]
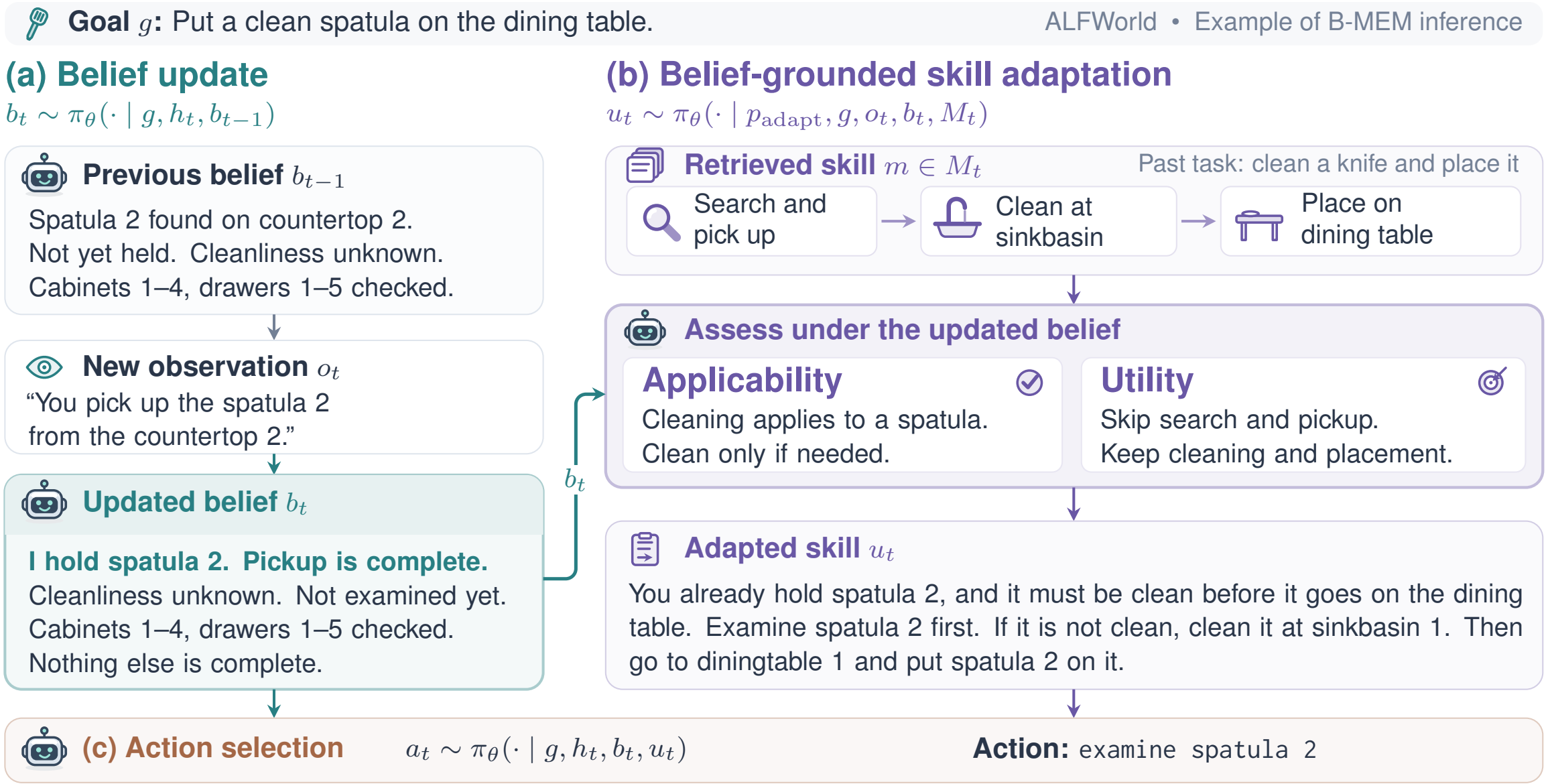

  \centering
    \resizebox{\textwidth}{!}{\begingroup
\input{figures/icons}%
\input{figures/palette}%
\colorlet{exInk}{bmInk}\colorlet{exMuted}{bmMuted}\colorlet{exRule}{bmRule}%
\colorlet{exBelief}{bmBelief}\colorlet{exMemory}{bmSkill}\colorlet{exAction}{bmAction}%
\begin{tikzpicture}[
  x=1cm,y=1cm,text=exInk,
  font=\sffamily\fontsize{8.3}{10.2}\selectfont,
  body/.style={anchor=north west,inner sep=0pt,align=left,
    font={\sffamily\fontsize{7.7}{10}\selectfont\hyphenpenalty=10000}},
  label/.style={anchor=west,inner sep=0pt,font=\sffamily\bfseries\fontsize{8.4}{10}\selectfont},
  title/.style={anchor=west,inner sep=0pt,font=\sffamily\bfseries\fontsize{10}{12}\selectfont},
  flow/.style={-{Stealth[length=4pt,width=4pt]},draw=exMuted,line width=0.8pt,rounded corners=3pt}
]
\useasboundingbox (0,-0.2) rectangle (16,8);
\fill[exRule!25,rounded corners=4pt] (0,7.55) rectangle (16,8);
\bmemicon{spatula}{0.32}{7.775}{exBelief}{0.52}
\node[anchor=west,inner sep=0pt] at (0.65,7.775)
  {\textbf{Goal $g$:} Put a clean spatula on the dining table.};
\node[anchor=east,inner sep=0pt,text=exMuted,font=\sffamily\fontsize{7.5}{9}\selectfont]
  at (15.8,7.775) {ALFWorld \;\textbullet\; Example of B-MEM inference};
\node[title,text=exBelief] at (0,7.22) {(a) Belief update};
\node[title,text=exMemory] at (6.25,7.22) {(b) Belief-grounded skill adaptation};
\node[anchor=west,inner sep=0pt,text=exBelief] at (0,6.82)
  {$b_t \sim \pi_\theta(\cdot\mid g,h_t,b_{t-1})$};
\node[anchor=west,inner sep=0pt,text=exMemory] at (6.25,6.82)
  {$u_t \sim \pi_\theta(\cdot\mid p_{\mathrm{adapt}},g,o_t,b_t,M_t)$};

\draw[draw=exRule,fill=exRule!12,rounded corners=5pt] (0,4.75) rectangle (5.6,6.5);
\bmemicon{robot}{0.41}{6.18}{exInk}{0.70}
\node[label] at (0.80,6.18) {Previous belief $b_{t-1}$};
\node[body,text width=5.12cm] at (0.24,5.85)
  {Spatula 2 found on countertop 2.\\
   Not yet held. Cleanliness unknown.\\
   Cabinets 1--4, drawers 1--5 checked.};
\draw[flow] (2.8,4.75) -- (2.8,4.48);
\draw[draw=exRule,fill=white,rounded corners=5pt] (0,3.3) rectangle (5.6,4.48);
\bmemicon{eye}{0.41}{4.20}{exBelief}{0.60}
\node[label] at (0.80,4.20) {New observation $o_t$};
\node[body,text width=5.12cm] at (0.24,3.95)
  {\textquotedblleft{}You pick up the spatula 2\\from the countertop 2.\textquotedblright};
\draw[flow,draw=exBelief] (2.8,3.3) -- (2.8,3.08);
\draw[draw=exBelief!40,fill=exBelief!5,rounded corners=5pt,line width=0.8pt]
  (0,0.85) rectangle (5.6,3.08);
\begin{scope}
\clip[rounded corners=5pt] (0,0.85) rectangle (5.6,3.08);
\fill[exBelief!11] (0,2.46) rectangle (5.6,3.08);
\end{scope}
\bmemicon{robot}{0.41}{2.78}{exInk}{0.70}
\node[label,text=exBelief] at (0.80,2.78) {Updated belief $b_t$};
\node[body,text width=5.12cm] at (0.24,2.29)
  {\textcolor{exBelief}{\textbf{I hold spatula 2. Pickup is complete.}}\\
   Cleanliness unknown. Not examined yet.\\
   Cabinets 1--4, drawers 1--5 checked.\\
   Nothing else is complete.};

\draw[draw=exMemory!25,fill=exMemory!3,rounded corners=5pt] (6.25,5.16) rectangle (16,6.5);
\bmemicon{memory}{6.66}{6.30}{exMemory}{0.65}
\node[label,text=exMemory] at (7.06,6.30) {Retrieved skill $m\in M_t$};
\node[anchor=east,inner sep=0pt,text=exMuted,font=\sffamily\fontsize{7.2}{9}\selectfont]
  at (15.76,6.30) {Past task: clean a knife and place it};
\draw[draw=exMemory!18,fill=white,rounded corners=3pt] (6.47,5.36) rectangle (9.07,6.08);
\draw[draw=exMemory!18,fill=white,rounded corners=3pt] (9.53,5.36) rectangle (12.19,6.08);
\draw[draw=exMemory!18,fill=white,rounded corners=3pt] (12.65,5.36) rectangle (15.77,6.08);
\bmemicon{search}{6.82}{5.72}{exMemory}{0.65}
\bmemicon{sink}{9.91}{5.72}{exMemory}{0.70}
\bmemicon{table}{13.05}{5.72}{exMemory}{0.70}
\node[anchor=west,inner sep=0pt,align=left,font=\sffamily\fontsize{7.7}{9.2}\selectfont]
  at (7.16,5.72) {Search and\\pick up};
\node[anchor=west,inner sep=0pt,align=left,font=\sffamily\fontsize{7.7}{9.2}\selectfont]
  at (10.3,5.72) {Clean at\\sinkbasin};
\node[anchor=west,inner sep=0pt,align=left,font=\sffamily\fontsize{7.7}{9.2}\selectfont]
  at (13.48,5.72) {Place on\\dining table};
\draw[flow,draw=exMemory!65] (9.12,5.72) -- (9.48,5.72);
\draw[flow,draw=exMemory!65] (12.24,5.72) -- (12.6,5.72);
\draw[flow,draw=exMemory] (11.12,5.16) -- (11.12,4.85);
\draw[draw=exMemory!40,fill=exMemory!8,rounded corners=5pt,line width=0.85pt]
  (6.25,2.95) rectangle (16,4.85);
\bmemicon{robot}{6.66}{4.57}{exInk}{0.64}
\node[label,text=exMemory] at (7.06,4.57) {Assess under the updated belief};
\draw[draw=exMemory!15,fill=white,rounded corners=3pt] (6.43,3.11) rectangle (11,4.30);
\draw[draw=exMemory!15,fill=white,rounded corners=3pt] (11.2,3.11) rectangle (15.82,4.30);
\node[title,text=exMemory] at (6.62,4.04) {Applicability};
\node[title,text=exMemory] at (11.39,4.04) {Utility};
\bmemicon{check}{10.66}{4.04}{exMemory}{0.55}
\bmemicon{target}{15.46}{4.04}{exMemory}{0.5}
\node[body,text width=4.18cm] at (6.62,3.77)
  {Cleaning applies to a spatula.\\Clean only if needed.};
\node[body,text width=4.23cm] at (11.39,3.77)
  {Skip search and pickup.\\Keep cleaning and placement.};
\draw[flow,draw=exBelief,line width=1pt] (5.6,2.0) -- (5.94,2.0) -- (5.94,3.92) -- (6.25,3.92);
\node[fill=white,inner sep=1pt,text=exBelief] at (5.94,3.03) {$b_t$};
\draw[flow,draw=exMemory] (11.12,2.95) -- (11.12,2.60);
\draw[draw=exMemory!30,fill=exMemory!3,rounded corners=5pt] (6.25,0.85) rectangle (16,2.60);
\bmemicon{guidance}{6.66}{2.30}{exMemory}{0.60}
\node[label,text=exMemory] at (7.06,2.30) {Adapted skill $u_t$};
\node[body,text width=9.3cm] at (6.49,1.96)
  {You already hold spatula 2, and it must be clean before it goes on the dining table.
   Examine spatula 2 first. If it is not clean, clean it at sinkbasin 1.
   Then go to diningtable 1 and put spatula 2 on it.};

\draw[flow,draw=exBelief] (2.8,0.85) -- (2.8,0.55);
\draw[flow,draw=exMemory] (11.12,0.85) -- (11.12,0.55);
\draw[draw=exAction!35,fill=exAction!5,rounded corners=5pt] (0,-0.12) rectangle (16,0.55);
\bmemicon{robot}{0.41}{0.21}{exInk}{0.70}
\node[label,text=exAction] at (0.80,0.22) {(c) Action selection};
\node[anchor=west,inner sep=0pt] at (4.16,0.22)
  {$a_t\sim\pi_\theta(\cdot\mid g,h_t,b_t,u_t)$};
\node[anchor=west,inner sep=0pt] at (10.06,0.22)
  {\textbf{Action:} \texttt{examine spatula 2}};
\end{tikzpicture}
\endgroup}
  \caption{\textbf{Example of \bmem{} inference.}
  (a) The belief update (Eq.~\ref{eq:belief}) incorporates pickup feedback to confirm possession while leaving cleanliness open.
  (b) Belief-grounded skill adaptation (Eq.~\ref{eq:adapt}) turns a knife-cleaning skill into an adapted skill for the held spatula, omitting completed search and pickup and keeping the remaining work.
  (c) Action selection (Eq.~\ref{eq:action}) uses the updated belief and guidance.}
  \label{fig:belief-examples}
\end{figure*}

\subsection{\bmem{} Framework}
\label{sec:bmem}

\bmem{} grounds procedural knowledge use in an explicit belief state that evolves with the interaction history.
At each environment step, a single model $\pi_\theta$ updates the belief, decides whether to query the skill bank, assesses and adapts any retrieved skills, and selects an action.
The belief, query, and action are generated in turn within the agent's response, whereas skill adaptation uses an additional call to the same model with an adaptation instruction $p_{\mathrm{adapt}}$.
The framework can be used through prompting or subsequent training.
Algorithm~\ref{alg:bmem} summarizes the inference procedure, and Figure~\ref{fig:belief-examples} illustrates its main steps in ALFWorld.
Detailed instructions are provided in Appendix~\ref{sec:prompts}.

\begin{algorithm}[t]
  \caption{\bmem{} Inference}
  \label{alg:bmem}
  \small
  \begin{algorithmic}[1]
    \Require Goal $g$, model $\pi_\theta$, adaptation instruction $p_{\mathrm{adapt}}$,
      skill bank $\mathcal{M}$, retriever $\mathrm{Ret}_k$, action horizon $H$
    \State Observe $o_0$ and initialize $h_0$ and $b_{-1}=\varnothing$
    \For{$t=0,\ldots,H-1$}
      \State $b_t\sim\pi_\theta(\cdot\mid g,h_t,b_{t-1})$
      \State $q_t\sim\pi_\theta(\cdot\mid g,h_t,b_t)$
      \State $u_t\gets\varnothing$
      \If{$q_t\neq\varnothing$} \Comment{Retrieve if needed}
        \State $M_t\gets\mathrm{Ret}_k(q_t;\mathcal{M})$
        \State $u_t\sim\pi_\theta(\cdot\mid p_{\mathrm{adapt}},g,o_t,b_t,M_t)$
        \Statex \hspace{\algorithmicindent}\hspace{\algorithmicindent}%
          \emph{Assess applicability and utility.}
        \Statex \hspace{\algorithmicindent}\hspace{\algorithmicindent}%
          \emph{Retain, modify, or omit skill content.}
      \EndIf
      \State $a_t\sim\pi_\theta(\cdot\mid g,h_t,b_t,u_t)$
      \State Execute $a_t$ and receive $o_{t+1}$ and termination signal
      \If{the episode terminates}
        \State \textbf{break}
      \EndIf
      \State Update $h_{t+1}$ with the new observation and
      \Statex \hspace{\algorithmicindent}%
        records $(b_t,q_t,u_t,a_t)$, retaining recent context
    \EndFor
  \end{algorithmic}
\end{algorithm}

\subsubsection{Belief Update}
\label{sec:belief}

In the POMDP formulation, the belief state is the posterior over $\mathcal{S}$ given the interaction history \citep{kaelbling1998planning}.
Computing this posterior requires $P$ and $\Omega$, which are unknown for language-agent tasks.
\bmem{} instead maintains a natural-language belief $b_t$, a recursively updated estimate of the environment state and task progress, following prior work \citep{lidayan2025abbel,jiang2026pabu}.

At each environment step, the agent updates its belief from the previous belief and the currently available evidence according to
\begin{equation}
  b_t \sim \pi_\theta(\cdot \mid g,h_t,b_{t-1}),
  \label{eq:belief}
\end{equation}
with $b_{-1}=\varnothing$.
Its content covers the estimated current state, completed and remaining work, and unverified facts.
The update is instructed to retain relevant evidence, revise contradicted assumptions, and keep observations apart from hypotheses.
Figure~\ref{fig:belief-examples}(a) illustrates how beliefs are updated in explicit natural language in response to new observations. 

\subsubsection{Belief-Grounded Skill Adaptation}
\label{sec:adapt}
Given the updated belief, the agent decides whether to retrieve skills and, if so, adapts them to the current situation.
The agent is prompted to query the bank when uncertain and generates $q_t\sim\pi_\theta(\cdot\mid g,h_t,b_t)$, where $q_t=\varnothing$ denotes acting without retrieval.
For a nonempty query, a fixed retriever $\mathrm{Ret}_k$ returns the top-$k$ skills $M_t=\mathrm{Ret}_k(q_t;\mathcal{M})$.
The same model combines and adapts these skills into a single adapted skill $u_t$ that provides execution guidance for the current situation as
\begin{equation}
  u_t \sim \pi_\theta(\cdot \mid p_{\mathrm{adapt}},g,o_t,b_t,M_t).
  \label{eq:adapt}
\end{equation}
The adaptation instruction $p_{\mathrm{adapt}}$ asks the model to assess two distinct properties of each skill relative to $(g,o_t,b_t)$.
\emph{Applicability} asks whether the skill's preconditions are supported by the current belief and whether its procedure is compatible with the observed constraints.
\emph{Utility} asks how the procedure and the knowledge it carries can contribute to the remaining task objectives.
A skill may be applicable but unhelpful when its subgoal is already complete.
A precondition that the belief marks as open calls for conditional guidance or verification rather than being treated as satisfied.

The output $u_t$ may retain, modify, or omit individual parts of $M_t$, so selection is over procedural content, not merely over whole skills.
If no content is useful, skill adaptation returns $u_t=\varnothing$.
We also set $M_t=u_t=\varnothing$ when $q_t=\varnothing$.
Figure~\ref{fig:belief-examples}(b) illustrates how a knife-cleaning skill becomes guidance for the held spatula.
The adapted skill omits completed search and pickup while retaining conditional cleaning and placement.

\subsubsection{Action Selection}
\label{sec:action}
The model then samples an action conditioned on the same belief and the resulting adapted guidance as
\begin{equation}
  a_t \sim \pi_\theta(\cdot \mid g,h_t,b_t,u_t).
  \label{eq:action}
\end{equation}
When no guidance is available, the model acts from its context and belief alone.
The resulting observation informs the next belief update.

\subsection{Training with Reinforcement Learning}
\label{sec:training}

We train the policy $\pi_\theta$ within the \bmem{} interaction framework using reinforcement learning.
We initialize the policy by cold-start supervised finetuning (SFT) \citep{ouyang2022training} on successful demonstrations collected with \bmem{} and then further optimize it with GRPO \citep{shao2024deepseekmath} following other skill-based RL work \citep{xia2026skillrl,wu2026memharness}.

For each training task, the policy samples a group of $G$ episodes $\{\tau_i\}_{i=1}^{G}$, and episode $i$ receives a terminal return $R_i$ determined by task success.
GRPO computes each episode's advantage by normalizing its return within the group,
\begin{equation}
  \hat A_i=\frac{R_i-\operatorname{mean}(\{R_j\}_{j=1}^{G})}{\operatorname{std}(\{R_j\}_{j=1}^{G})},
  \label{eq:adv}
\end{equation}
and the policy maximizes the clipped surrogate objective
\begin{equation}
  \begin{split}
    \mathcal{J}(\theta)
      ={}&\frac{1}{G}\sum_{i=1}^{G}\frac{1}{|\tau_i|}\sum_{t\in\tau_i}
        \min\bigl(\rho_{i,t}\hat A_i,\ \bar\rho_{i,t}\hat A_i\bigr) \\
       &-\beta\,D_{\mathrm{KL}}\bigl(\pi_\theta\,\Vert\,\pi_{\mathrm{ref}}\bigr),
  \end{split}
  \label{eq:grpo}
\end{equation}
where $\tau_i$ ranges over the tokens the policy generated in episode $i$, $\rho_{i,t}$ is the likelihood ratio of such a token under the current and the rollout policy, $\bar\rho_{i,t}=\operatorname{clip}(\rho_{i,t},1-\epsilon,1+\epsilon)$, and $\pi_{\mathrm{ref}}$ is the finetuned initialization.
As in inference, a single policy $\pi_\theta$ produces every output of an episode, including both the agent's responses (belief $b_t$, query $q_t$, and reasoning with action $a_t$) and the skill-adaptation responses $u_t$ of Eq.~\ref{eq:adapt}.
Environment observations and injected guidance are context only and receive no loss.
When skill-adaptation responses are included in the objective, their tokens receive the same episode advantage as the agent's responses, without a separate reward or loss weight.

To control retrieval frequency during training, we optionally penalize episodes whose query counts fall outside a target range $[n_{\min},n_{\max}]$.
When enabled, this penalty modifies the return used to compute the advantages in Eq.~\ref{eq:adv} according to
\begin{equation}
  R_i=R_{\mathrm{base},i}
    -\lambda\,\mathbf{1}
    \{N_{q,i}\notin[n_{\min},n_{\max}]\},
  \label{eq:query-range}
\end{equation}
where $R_{\mathrm{base},i}$ is the task return, $N_{q,i}$ is the number of queries in episode $i$, and $\lambda$ controls the penalty strength.
Without this penalty, $R_i=R_{\mathrm{base},i}$.
\section{Experiments}
\label{sec:experiments}

\begin{table*}[t]
  \centering
  \small
  \setlength{\tabcolsep}{3pt}
  \setlength{\aboverulesep}{0pt}\setlength{\belowrulesep}{0pt}
  \renewcommand{\arraystretch}{1.2}
  \begin{tabular}{@{}l@{\hspace{8pt}}lcccccc>{\columncolor{avgbg}}c>{\columncolor{avgbg}[\tabcolsep][0pt]}c@{}}
    \toprule
    & & \multicolumn{2}{c}{\modelname{GPT-6-luna}} & \multicolumn{2}{c}{\modelname{Qwen3-235B-A22B}} & \multicolumn{2}{c}{\begin{tabular}{@{}c@{}}\modelname{Qwen2.5-7B}\\(Finetuned)\end{tabular}} & \multicolumn{2}{>{\columncolor{avgbg}[\tabcolsep][0pt]}c@{}}{Average} \\
    \cmidrule(lr){3-4}\cmidrule(lr){5-6}\cmidrule(lr){7-8}\cmidrule(lr){9-10}
    & Method & SR (\%) $\uparrow$ & Steps $\downarrow$ & SR (\%) $\uparrow$ & Steps $\downarrow$ & SR (\%) $\uparrow$ & Steps $\downarrow$ & SR (\%) $\uparrow$ & Steps $\downarrow$ \\
    \midrule
    \multirow{5}{*}[-1.4pt]{\textbf{ALFWorld}}
    & ReAct & 65.7 & 25.7 & 48.6 & 32.4 & 45.7 & 33.1 & 53.3 & 30.4 \\
    & ExpRAG & 76.4 & 21.9 & \underline{66.4} & 27.9 & 75.7 & 23.6 & \underline{72.9} & 24.4 \\
    & ReMem & 72.1 & 24.2 & 55.7 & 30.8 & \underline{77.9} & 22.4 & 68.6 & 25.8 \\
    & MemHarness & \underline{82.1} & 18.8 & 52.9 & 33.9 & 70.7 & 23.3 & 68.6 & 25.3 \\
    \cmidrule[\lightrulewidth]{2-10}
    & \bmem{} (ours) & \textbf{90.7} & 17.8 & \textbf{72.9} & 25.9 & \textbf{82.9} & 20.2 & \textbf{82.1} & 21.3 \\
    \midrule
    \multirow{5}{*}[-1.4pt]{\textbf{WebShop}}
    & ReAct & 26.0 & 14.0 & \underline{11.6} & 13.1 & 25.2 & 10.1 & 20.9 & 12.4 \\
    & ExpRAG & \underline{32.0} & 12.4 & 6.0 & 13.9 & 40.0 & 8.2 & \underline{26.0} & 11.5 \\
    & ReMem & 18.8 & 13.3 & 7.6 & 14.2 & \underline{41.2} & 8.2 & 22.5 & 11.9 \\
    & MemHarness & 27.6 & 14.0 & 2.0 & 14.3 & 20.4 & 12.7 & 16.7 & 13.7 \\
    \cmidrule[\lightrulewidth]{2-10}
    & \bmem{} (ours) & \textbf{36.8} & 11.6 & \textbf{21.2} & 12.1 & \textbf{42.8} & 8.5 & \textbf{33.6} & 10.8 \\
    \bottomrule
  \end{tabular}
  \caption{\textbf{Framework evaluation before task-specific RL.}
  Success rate (SR, \%) and mean environment steps per episode on ALFWorld and WebShop.
  Average (shaded) is the unweighted mean over the three models.
  ExpRAG and ReMem use our fixed skill bank without a belief.
  MemHarness uses its released memory bank and adaptation prompt in the same harness.
  Bold / underline mark the best / second-best SR in each column within each environment.}
  \label{tab:framework}
\end{table*}

We evaluate whether \bmem{} enables reliable skill use across skill-augmented agent settings through three research questions.
\begin{enumerate}[label=\textbf{RQ\arabic*.},leftmargin=*,itemsep=2pt,topsep=3pt]
  \item Is \bmem{} effective as an inference framework for skill-augmented agents (Section~\ref{sec:inference})?
  \item Does reliable skill use help the agent learn the task environment efficiently through reinforcement learning (Section~\ref{sec:rl})?
  \item Does \bmem{} extend to a production-grade CLI agent (Section~\ref{sec:cua})?
\end{enumerate}

\subsection{RQ1: \bmem{} Is an Effective Skill-Augmented Generation Framework}
\label{sec:inference}
We compare \bmem{} with direct skill augmentation and with prior skill-adaptation methods that do not condition on an explicit belief state, and then examine how belief-grounded adaptation contributes to the gains through component ablations and an inference-cost analysis.

\subsubsection{Experimental Setup}
\paragraph{Benchmarks.}
We use ALFWorld \citep{shridhar2020alfworld} for embodied household tasks and WebShop \citep{yao2022webshop} for web-shopping tasks.
We report success rate (SR) and the mean number of environment steps over all episodes.

\paragraph{Baselines.}
We include ReAct \citep{yao2022react} as a baseline that does not use skills, alongside two skill-augmented baselines from \citet{wei2025evo}.
ExpRAG directly inserts retrieved skills into the agent's context, while ReMem refines them based on the task goal and recent history.
We also include MemHarness \citep{wu2026memharness}, another memory reconstruction method that incorporates the most recent observation when reconstructing retrieved memories.
Neither ReMem nor MemHarness conditions skill adaptation on an explicit belief state.
All methods run in the same interaction harness.
ExpRAG, ReMem, and \bmem{} share our skill bank, while MemHarness uses its released bank.

\paragraph{Implementation.}
We evaluate \modelname{GPT-6-luna} \citep{openai2026gpt6luna}, \modelname{Qwen3-235B-A22B} \citep{yang2025qwen3technicalreport}, and \modelname{Qwen2.5-7B-Instruct} \citep{qwen2025qwen25technicalreport}; the first two use prompting only, and the 7B model is supervised-finetuned on \modelname{GPT-6-luna} trajectories from each benchmark's training tasks so that it follows each framework's interaction protocol.
Following prior work \citep{li2026skillsinjector}, we construct each bank by using \modelname{Qwen3-235B-A22B} to extract skills from expert trajectories for the benchmark's training tasks, released in AgentTraj-L \citep{xi2025agentgym}. Each skill consists of a name, a description, and content, and we retrieve the top-$k$ skills by cosine similarity between the BGE-M3 embeddings \citep{chen2024m3} of the query and each skill's description. To focus on reliable skill use, we keep the skill banks fixed throughout.

\subsubsection{Results}
\paragraph{Main Results.}
As shown in Table~\ref{tab:framework}, \bmem{} achieves the highest success rate for all three models in both environments.
It also achieves the highest average success rate and takes the fewest environment steps on average, improving both task performance and execution efficiency.

ReMem and MemHarness, which refine retrieved skills without an explicit belief, can underperform ExpRAG's direct use of retrieved skills, and their ranking relative to ExpRAG varies across models.
In contrast, \bmem{} consistently outperforms all baselines across models and environments.
These results suggest that adapting skills from only the task goal and recent observations is limited.
Grounding adaptation in the agent's explicit belief is important for determining which parts of a skill still apply.

\begin{table}[t]
  \centering
  \small
  \setlength{\tabcolsep}{1.8pt}
  \renewcommand{\arraystretch}{1.2}
  \begin{tabular}{@{}lcccc@{}}
    \toprule
    & \multicolumn{2}{c}{ALFWorld} & \multicolumn{2}{c}{WebShop} \\
    \cmidrule(lr){2-3}\cmidrule(lr){4-5}
    Method & SR (\%) $\uparrow$ & Steps $\downarrow$ & SR (\%) $\uparrow$ & Steps $\downarrow$ \\
    \midrule
    w/o adaptation & \underline{79.3} & 22.5 & \underline{29.7} & 11.7 \\
    w/o belief conditioning & 78.8 & 23.2 & 25.1 & 12.1 \\
    \midrule
    \bmem{} (full) & \textbf{82.1} & 21.3 & \textbf{33.6} & 10.8 \\
    \bottomrule
  \end{tabular}
  \caption{\textbf{Component ablations of \bmem{}.}
  Average SR (\%) and steps over the three models of Table~\ref{tab:framework}.
  Per-model results are in Appendix Table~\ref{tab:framework-ablation-full}.
  Bold / underline mark the best / second-best SR in each column.}
  \label{tab:framework-ablation}
  \vspace{-2mm}
\end{table}

\begin{table*}[t]
  \centering
  \small
  \setlength{\tabcolsep}{4.5pt}
  \renewcommand{\arraystretch}{1.2}
  \begin{tabular}{@{}lccccccccc@{}}
    \toprule
    & \multicolumn{7}{c}{ALFWorld SR (\%)} & \multicolumn{2}{c}{WebShop} \\
    \cmidrule(lr){2-8}\cmidrule(lr){9-10}
    Method & Pick & Look & Clean & Heat & Cool & Pick2 & Average & Score & SR (\%) \\
    \midrule
    \rowcolor{envbg}\multicolumn{10}{c}{\textbf{RL without skills}} \\
    PPO & 92.3 & 64.0 & 92.5 & 89.5 & 80.3 & 68.8 & 80.4 & 81.4 & 68.7 \\
    RLOO & 87.6 & 78.2 & 87.3 & 81.3 & 71.9 & 48.9 & 75.5 & 80.3 & 65.7 \\
    GRPO & 90.8 & 66.1 & 89.3 & 74.7 & 72.5 & 64.7 & 77.6 & 79.3 & 66.1 \\
    GiGPO & 97.7 & 82.7 & \textbf{98.8} & 83.7 & 89.3 & 79.2 & 90.8 & 84.4 & 72.8 \\
    \midrule
    \rowcolor{envbg}\multicolumn{10}{c}{\textbf{RL with skills or memory}} \\
    EvolveR & 64.9 & 33.3 & 46.4 & 13.3 & 33.3 & 33.3 & 43.8 & 42.5 & 17.6 \\
    SkillRL & 97.9 & 71.4 & 90.0 & 90.0 & 95.5 & 87.5 & 89.9 & 85.2 & 72.7 \\
    Skill1 & \textbf{100.0} & \underline{98.6} & \underline{97.3} & \textbf{99.2} & \underline{96.1} & \underline{96.0} & \underline{97.5} & \underline{89.7} & \textbf{82.9} \\
    MemHarness & 87.0 & 78.6 & 97.0 & 87.5 & 71.4 & 90.0 & 85.2 & 87.4 & 75.6 \\
    \midrule
    \bmem{} (ours) & \underline{99.0} & \textbf{100.0} & \textbf{98.8} & \underline{97.9} & \textbf{98.7} & \textbf{98.6} & \textbf{98.8} & \textbf{90.3} & \underline{82.0} \\
    \bottomrule
  \end{tabular}
  \caption{\textbf{Comparison with RL-based agents using \modelname{Qwen2.5-7B-Instruct}.}
  ALFWorld success rate and WebShop score and success rate (SR).
  For WebShop, the score is the average reward measuring how well the purchased product matches the requested attributes, options, and price, and SR is the fraction of episodes with a perfect match.
  Bold / underline mark the best / second-best values in each column.}
  \label{tab:main}
  \vspace{-3mm}
\end{table*}

\paragraph{Ablations.}
\label{sec:ablations}
Table~\ref{tab:framework-ablation} reports two component ablations of \bmem{}.
In both variants, the belief remains in the policy model's context, so only the handling of retrieved skills changes.
\emph{w/o adaptation} skips the adaptation call and places the retrieved skills in the policy model's context unchanged, leaving the policy model to apply them using its belief.
\emph{w/o belief conditioning} keeps the adaptation call but omits the belief from its context, so skills are adapted from the task goal and the current observation alone before being placed in the policy model's context.

The full framework achieves the highest average success rate in both environments.
Without belief conditioning, adapted skills offer no advantage over raw skills, even though the policy model retains access to the belief state.
Since the belief is present in the policy model's context in both variants, this gap does not stem from the belief's availability to the agent.
Rather, the belief must be visible during adaptation itself, and adaptation is beneficial only when it is grounded in the agent's current state.

\paragraph{Inference Cost.}
\label{sec:cost}
Table~\ref{tab:cost} compares the inference cost of \bmem{} and w/o adaptation using the finetuned \modelname{Qwen2.5-7B} agents on ALFWorld.
\bmem{} requires fewer steps than w/o adaptation while achieving a higher success rate.
Fewer steps entail fewer policy calls, and the resulting reduction in policy computation offsets most of the additional cost of the skill adaptation calls.
As a result, the total inference cost per episode remains nearly unchanged, at 390 TFLOPs for \bmem{} versus 382 TFLOPs for w/o adaptation.

\subsection{RQ2: \bmem{} Enables Effective Reinforcement Learning}
\label{sec:rl}
Reliable skill use can also help an agent learn the task environment efficiently during policy optimization, since adapted skills point the policy toward actions that succeed before it has discovered them on its own.
We test whether this leads to effective RL by training \bmem{} on ALFWorld and WebShop with the procedure of Section~\ref{sec:training}, examining final task performance and how skill use changes as the agent learns.

\subsubsection{Experimental Setup}
\paragraph{Training.}
Following skill-augmented RL work \citep{xia2026skillrl,shi2026skill1}, we cold-start \modelname{Qwen2.5-7B-Instruct} with supervised finetuning on successful \modelname{GPT-6-luna} demonstrations collected with \bmem{}, and then train it with GRPO as described in Section~\ref{sec:training}, with the full configuration given in Appendix~\ref{sec:rl-details}.

\paragraph{Baselines.}
We compare with RL-only methods, including PPO \citep{schulman2017proximal}, RLOO \citep{ahmadian2024back}, GRPO \citep{shao2024deepseekmath}, and GiGPO \citep{feng2026group}, and with memory- or skill-augmented RL methods that retrieve, evolve, or reconstruct procedural knowledge, including SkillRL \citep{xia2026skillrl}, Skill1 \citep{shi2026skill1}, and MemHarness \citep{wu2026memharness}.

\subsubsection{Results}
Table~\ref{tab:main} shows that \bmem{} achieves state-of-the-art performance among the compared methods, with an average ALFWorld success rate of 98.8\% and a WebShop score of 90.3.
These results support our hypothesis that reliable skill use helps the agent learn the task environment efficiently.
While the other skill-based RL agents co-evolve their skill libraries during training, \bmem{} achieves these results with a fixed skill bank by learning to use its skills robustly.

\begin{figure}[!tb]
  \centering
  \includegraphics[width=0.95\columnwidth]{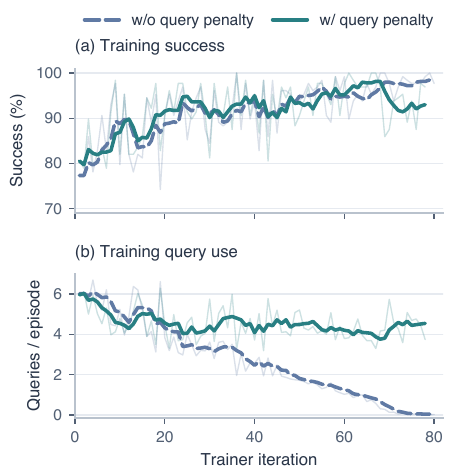}
  \caption{\textbf{Task performance and skill use during RL on ALFWorld.}
  Training success (a) and queries per episode (b) without and with the query penalty.}
  \label{fig:rl-training}
  \vspace{-2mm}
\end{figure}

\paragraph{Skill Internalization Dynamics.}
Figure~\ref{fig:rl-training} shows how this learning unfolds.
Early in training, the agent relies on retrieved skills, and belief-grounded skill use lets its success rise quickly and stably.
As training proceeds, the agent queries the skill bank less and less while its success keeps improving, and by the end it solves tasks with almost no retrieval.
This pattern suggests that the knowledge carried by the skills has been absorbed into the model's parameters, consistent with skill internalization \citep{lu2026skill0,wang2026skill}, in which skills first support efficient learning of the task environment and are then no longer needed at inference.
When continued skill use is desirable, for example if the environment or the skill bank may change, the query penalty of Eq.~\ref{eq:query-range} keeps the agent querying throughout training while its success remains comparable.

\subsection{RQ3: \bmem{} Extends to a Production-Grade CLI Agent}
\label{sec:cua}
We further evaluate \bmem{} in a production-grade CLI agent that uses skills retrieved in realistic scenarios.

\subsubsection{Experimental Setup}
We evaluate on SkillsBench \citep{li2026skillsbench} under the most realistic skill-usage setting of \citet{liu2026well}, where the hand-written skills are removed and the agent receives the top-five skills retrieved from 34k real-world skills.
We run the Codex CLI agent \citep{openai2025codex} with \modelname{GPT-6-luna} and \modelname{GPT-6-sol} without skills, with the retrieved skills, and with \bmem{}, and report the mean verifier reward.
To implement \bmem{} in the Codex CLI agent, we use a Codex \texttt{PostToolUse} hook that inserts the \bmem{} instruction into the agent's context when it loads a skill file, so that the agent states its belief about the environment and the task and adapts the retrieved skills to this belief before continuing. Implementation details are in Appendix~\ref{app:codex}.

\begin{figure}[!tb]
  \centering
  \includegraphics[width=0.95\columnwidth]{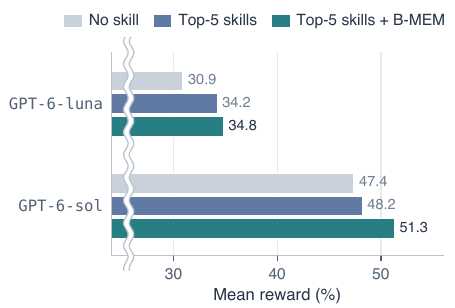}
  \caption{\textbf{Codex on SkillsBench in the realistic skill-usage setting.}
  Mean reward over 84 tasks under three conditions.
  The agent uses no skills, the top-five retrieved skills, or \bmem{} with those skills.}
  \label{fig:cua}
  \vspace{-3mm}
\end{figure}

\subsubsection{Results}
As Figure~\ref{fig:cua} shows, simply adding the \bmem{} process in agentic contexts yields the highest mean reward for both models, with 34.8\% for \modelname{GPT-6-luna} and 51.3\% for \modelname{GPT-6-sol}.
For a CLI agent, what matters is understanding the current file structure and task progress, adapting the given skills accordingly, and checking whether the current environment is properly configured.
Our case study in Appendix~\ref{app:codex} shows that explicitly revisiting these considerations and adjusting subsequent actions accordingly helps the agent catch mistakes that arise in such contexts. 

\section{Conclusion}
In this work, we argue that effective use of procedural knowledge in the form of skills requires estimating the agent's current situation and adapting retrieved skills accordingly.
To this end, we propose \bmem{}, a framework that explicitly represents this estimate as a belief state and uses it to assess the applicability and utility of retrieved skills and to adapt them for execution.
Experiments show that \bmem{} is effective both as an inference framework for skill-augmented agents and as a foundation for reinforcement learning.
Its benefit also extends to a production-grade CLI agent.
Taken together, these results show that grounding skill adaptation in an explicit belief state is key to the reliable use of external procedural knowledge.

\section*{Limitations}
Our evaluation is limited to text-based environments, in which observations, actions, and skills are all expressed in language, including embodied household tasks rendered as text, web shopping, and a command-line agent.
AI agents, however, are increasingly deployed across diverse domains with richer perception, such as graphical user interfaces and physical robotic tasks.
In these domains, the agent perceives its situation largely through image and video inputs, such as screenshots of the interface or camera streams of the surrounding scene, and skills may themselves include visual demonstrations or low-level control routines.
How to represent the belief state in such settings, and how to use it together with existing memory-based approaches to assess and adapt retrieved skills, remains an open question for future work.

In addition, the belief state in \bmem{} is generated entirely by the language model rather than computed from an explicit model of the environment, and more formal treatments of belief estimation are another direction we leave for future work.

\section*{Ethics Statement}
Skills are distilled from past experience or collected from public sources, and may therefore contain malicious content, such as injected instructions, or private information from the interactions they were derived from.
\bmem{} adapts retrieved skills to the agent's current situation but does not verify their safety or filter sensitive content.
Skill banks should therefore be curated and used with care when deploying skill-augmented agents.

\FloatBarrier
\bibliography{custom}

@misc{yang2025qwen3technicalreport,
      title={Qwen3 Technical Report}, 
      author={An Yang and Anfeng Li and Baosong Yang and Beichen Zhang and Binyuan Hui and Bo Zheng and Bowen Yu and Chang Gao and Chengen Huang and Chenxu Lv and Chujie Zheng and Dayiheng Liu and Fan Zhou and Fei Huang and Feng Hu and Hao Ge and Haoran Wei and Huan Lin and Jialong Tang and Jian Yang and Jianhong Tu and Jianwei Zhang and Jianxin Yang and Jiaxi Yang and Jing Zhou and Jingren Zhou and Junyang Lin and Kai Dang and Keqin Bao and Kexin Yang and Le Yu and Lianghao Deng and Mei Li and Mingfeng Xue and Mingze Li and Pei Zhang and Peng Wang and Qin Zhu and Rui Men and Ruize Gao and Shixuan Liu and Shuang Luo and Tianhao Li and Tianyi Tang and Wenbiao Yin and Xingzhang Ren and Xinyu Wang and Xinyu Zhang and Xuancheng Ren and Yang Fan and Yang Su and Yichang Zhang and Yinger Zhang and Yu Wan and Yuqiong Liu and Zekun Wang and Zeyu Cui and Zhenru Zhang and Zhipeng Zhou and Zihan Qiu},
      year={2025},
      eprint={2505.09388},
      archivePrefix={arXiv},
      primaryClass={cs.CL},
      url={https://arxiv.org/abs/2505.09388}, 
}

@misc{qwen2025qwen25technicalreport,
      title={{Qwen2.5} Technical Report}, 
      author={An Yang and Baosong Yang and Beichen Zhang and Binyuan Hui and Bo Zheng and Bowen Yu and Chengyuan Li and Dayiheng Liu and Fei Huang and Haoran Wei and Huan Lin and Jian Yang and Jianhong Tu and Jianwei Zhang and Jianxin Yang and Jiaxi Yang and Jingren Zhou and Junyang Lin and Kai Dang and Keming Lu and Keqin Bao and Kexin Yang and Le Yu and Mei Li and Mingfeng Xue and Pei Zhang and Qin Zhu and Rui Men and Runji Lin and Tianhao Li and Tianyi Tang and Tingyu Xia and Xingzhang Ren and Xuancheng Ren and Yang Fan and Yang Su and Yichang Zhang and Yu Wan and Yuqiong Liu and Zeyu Cui and Zhenru Zhang and Zihan Qiu},
      year={2025},
      eprint={2412.15115},
      archivePrefix={arXiv},
      primaryClass={cs.CL},
      url={https://arxiv.org/abs/2412.15115}, 
}

@misc{openai2025codex,
  author       = {{OpenAI}},
  title        = {{Codex CLI}: Lightweight coding agent that runs in your terminal},
  howpublished = {\url{https://github.com/openai/codex}},
  year         = {2025}
}

@misc{openai2026gpt6luna,
  title        = {Introducing {GPT-6} Sol and Luna},
  author       = {{OpenAI}},
  year         = {2026},
  howpublished = {\url{https://openai.com/index/introducing-gpt-6-sol-and-luna}}
}

@inproceedings{chen2024m3,
  title={M3-embedding: Multi-linguality, multi-functionality, multi-granularity text embeddings through self-knowledge distillation},
  author={Chen, Jianlyu and Xiao, Shitao and Zhang, Peitian and Luo, Kun and Lian, Defu and Liu, Zheng},
  booktitle={Findings of the association for computational linguistics: ACL 2024},
  pages={2318--2335},
  year={2024}
}

@article{wang2026skill,
  title={Skill-sd: Skill-conditioned self-distillation for multi-turn llm agents},
  author={Wang, Hao and Wang, Guozhi and Xiao, Han and Zhou, Yufeng and Pan, Yue and Wang, Jichao and Xu, Ke and Wen, Yafei and Ruan, Xiaohu and Chen, Xiaoxin and others},
  journal={arXiv preprint arXiv:2604.10674},
  year={2026}
}

@article{lu2026skill0,
  title={Skill0: In-context agentic reinforcement learning for skill internalization},
  author={Lu, Zhengxi and Yao, Zhiyuan and Wu, Jinyang and Han, Chengcheng and Gu, Qi and Cai, Xunliang and Lu, Weiming and Xiao, Jun and Zhuang, Yueting and Shen, Yongliang},
  journal={arXiv preprint arXiv:2604.02268},
  year={2026}
}

@article{su2026skill,
  title={Skill retrieval augmentation for agentic ai},
  author={Su, Weihang and Long, Jianming and Ai, Qingyao and He, Qiaozhi and Tang, Yichen and Wang, Changyue and Tu, Yiteng and Wang, Yingbo and Liu, Yiqun},
  journal={arXiv preprint arXiv:2604.24594},
  year={2026}
}

@article{wu2026memharness,
  title={Memharness: Memory is reconstructed, not replayed},
  author={Wu, Rong and Fu, Daocheng and Wen, Licheng and Yang, Xuemeng and Zou, Shu and Mei, Jianbiao and Wang, Yuxin and Zhang, Hairong and Yang, Yu and Hu, Tao and others},
  journal={arXiv preprint arXiv:2607.28272},
  year={2026}
}

@article{chhikara2025mem0,
  title={Mem0: Building production-ready ai agents with scalable long-term memory},
  author={Chhikara, Prateek and Khant, Dev and Aryan, Saket and Singh, Taranjeet and Yadav, Deshraj},
  journal={arXiv preprint arXiv:2504.19413},
  year={2025}
}

@article{xia2026skillrl,
  title={Skillrl: Evolving agents via recursive skill-augmented reinforcement learning},
  author={Xia, Peng and Chen, Jianwen and Wang, Hanyang and Liu, Jiaqi and Zeng, Kaide and Wang, Yu and Han, Siwei and Zhou, Yiyang and Zhao, Xujiang and Chen, Haifeng and others},
  journal={arXiv preprint arXiv:2602.08234},
  year={2026}
}

@article{shi2026skill1,
  title={Skill1: Unified evolution of skill-augmented agents via reinforcement learning},
  author={Shi, Yaorui and Chen, Yuxin and Lu, Zhengxi and Miao, Yuchun and Liu, Shugui and Gu, Qi and Cai, Xunliang and Wang, Xiang and Zhang, An},
  journal={arXiv preprint arXiv:2605.06130},
  year={2026}
}

@article{wei2025evo,
  title={Evo-memory: Benchmarking llm agent test-time learning with self-evolving memory},
  author={Wei, Tianxin and Sachdeva, Noveen and Coleman, Benjamin and He, Zhankui and Bei, Yuanchen and Ning, Xuying and Ai, Mengting and Li, Yunzhe and He, Jingrui and Chi, Ed H and others},
  journal={arXiv preprint arXiv:2511.20857},
  year={2025}
}

@inproceedings{zhao2024expel,
  title={Expel: Llm agents are experiential learners},
  author={Zhao, Andrew and Huang, Daniel and Xu, Quentin and Lin, Matthieu and Liu, Yong-Jin and Huang, Gao},
  booktitle={Proceedings of the AAAI Conference on Artificial Intelligence},
  volume={38},
  number={17},
  pages={19632--19642},
  year={2024}
}

@inproceedings{ouyang2026reasoningbank,
  title={Reasoningbank: Scaling agent self-evolving with reasoning memory},
  author={Ouyang, Siru and Yan, Jun and Hsu, I and Chen, Yanfei and Jiang, Ke and Wang, Zifeng and Han, Rujun and Le, Long and Daruki, Samira and Tang, Xiangru and others},
  booktitle={International Conference on Learning Representations},
  volume={2026},
  pages={94327--94354},
  year={2026}
}

@article{kang2026skillret,
  title={SkillRet: A large-scale benchmark for skill retrieval in LLM agents},
  author={Kang, Ryangkyung and Cho, Hongcheol and Kim, Youngeun},
  journal={arXiv preprint arXiv:2605.05726},
  year={2026}
}

@article{zheng2026skillrouter,
  title={Skillrouter: Skill routing for llm agents at scale},
  author={Zheng, YanZhao and Zhang, ZhenTao and Ma, Chao and Yu, YuanQiang and Zhu, JiHuai and Wu, Yong and Xu, Tianze and Dong, Baohua and Zhu, Hangcheng and Huang, Ruohui and others},
  journal={arXiv preprint arXiv:2603.22455},
  year={2026}
}

@article{smallwood1973optimal,
  title={The optimal control of partially observable Markov processes over a finite horizon},
  author={Smallwood, Richard D and Sondik, Edward J},
  journal={Operations research},
  volume={21},
  number={5},
  pages={1071--1088},
  year={1973},
  publisher={INFORMS}
}

@article{kaelbling1998planning,
  title={Planning and acting in partially observable stochastic domains},
  author={Kaelbling, Leslie Pack and Littman, Michael L and Cassandra, Anthony R},
  journal={Artificial intelligence},
  volume={101},
  number={1-2},
  pages={99--134},
  year={1998},
  publisher={Elsevier}
}

@article{yao2022react,
  title={React: Synergizing reasoning and acting in language models},
  author={Yao, Shunyu and Zhao, Jeffrey and Yu, Dian and Du, Nan and Shafran, Izhak and Narasimhan, Karthik and Cao, Yuan},
  journal={arXiv preprint arXiv:2210.03629},
  year={2022}
}

@article{singh2026agent,
  title={Agent-brace: Decoupling beliefs from actions in long-horizon tasks via verbalized state uncertainty},
  author={Singh, Joykirat and Khan, Zaid and Prasad, Archiki and Chen, Justin Chih-Yao and Nambi, Akshay and Lee, Hyunji and Stengel-Eskin, Elias and Bansal, Mohit},
  journal={arXiv preprint arXiv:2605.11436},
  year={2026}
}

@inproceedings{kim2025reflact,
  title={Reflact: World-grounded decision making in llm agents via goal-state reflection},
  author={Kim, Jeonghye and Rhee, Sojeong and Kim, Minbeom and Kim, Dohyung and Lee, Sangmook and Sung, Youngchul and Jung, Kyomin},
  booktitle={Proceedings of the 2025 Conference on Empirical Methods in Natural Language Processing},
  pages={33433--33465},
  year={2025}
}

@article{lidayan2025abbel,
  title={ABBEL: Learning Natural-Language Belief States for Memory-Efficient Interaction},
  author={Lidayan, Aly and Bjorner, Jakob and Golechha, Satvik and Goyal, Kartik and Suhr, Alane},
  journal={arXiv preprint arXiv:2512.20111},
  year={2025}
}

@article{jiang2026pabu,
  title={PABU: Progress-Aware Belief Update for Efficient LLM Agents},
  author={Jiang, Haitao and Ge, Lin and Cai, Hengrui and Song, Rui},
  journal={arXiv preprint arXiv:2602.09138},
  year={2026}
}

@article{jiang2026skillreason,
  title={SkillReason: Reasoning-Enhanced Agent Skill Retrieval for Implicit User Requests},
  author={Jiang, Donghong and Lin, Endian and Cui, Luoping and Liu, Hanqing and Liu, Mingjie and Yang, Fan and Wang, Hong and Yang, Zhao and Zhu, Chuang},
  journal={arXiv preprint arXiv:2608.08640},
  year={2026}
}

@article{tank2026regression,
  title={The Regression Tax: Decomposing Why Skills Help and Hurt LLM Agents},
  author={Tank, Darshan and Nama, Baran},
  journal={arXiv preprint arXiv:2607.22520},
  year={2026}
}

@article{lin2026not,
  title={When Not to Imitate: Boundary-Aware Skill Memory for Reliable Tool-Use LLM Agents},
  author={Lin, Zihan and Chen, Zhenyu and Wei, Jiawen and Wang, Xiaohan and Cao, Jie and Chai, Jiajun and Lin, Wei and Yin, Guojun and He, Ran},
  journal={arXiv preprint arXiv:2608.22339},
  year={2026}
}

@article{hu2026continual,
  title={When continual learning moves to memory: A study of experience reuse in llm agents},
  author={Hu, Qisheng and Long, Quanyu and Wang, Wenya},
  journal={arXiv preprint arXiv:2604.27003},
  year={2026}
}

@article{wang2026not,
  title={Not All Skills Help: Measuring and Repairing Agent Knowledge},
  author={Wang, Yixuan and Zhou, Yiyang and Liang, Yiming and Zhang, Congyu and Liu, Fuxiao and Zhou, Jiawei and Yao, Huaxiu},
  journal={arXiv preprint arXiv:2606.15390},
  year={2026}
}

@article{li2026skillsinjector,
  title={SkillsInjector: Dynamic Skill Context Construction for LLM Agents},
  author={Li, Yanchao and Liu, Wanhao and Gao, Ben and Xie, Jiaqing and Ai, Zhehong and Zou, Na and Li, Yuqiang and Fu, Tianfan},
  journal={arXiv preprint arXiv:2605.29794},
  year={2026}
}

@article{shao2024deepseekmath,
  title={Deepseekmath: Pushing the limits of mathematical reasoning in open language models},
  author={Shao, Zhihong and Wang, Peiyi and Zhu, Qihao and Xu, Runxin and Song, Junxiao and Bi, Xiao and Zhang, Haowei and Zhang, Mingchuan and Li, YK and Wu, Yang and others},
  journal={arXiv preprint arXiv:2402.03300},
  year={2024}
}

@article{feng2026group,
  title={Group-in-group policy optimization for llm agent training},
  author={Feng, Lang and Xue, Zhenghai and Liu, Tingcong and An, Bo},
  journal={Advances in Neural Information Processing Systems},
  volume={38},
  pages={46375--46408},
  year={2026}
}

@article{schulman2017proximal,
  title={Proximal policy optimization algorithms},
  author={Schulman, John and Wolski, Filip and Dhariwal, Prafulla and Radford, Alec and Klimov, Oleg},
  journal={arXiv preprint arXiv:1707.06347},
  year={2017}
}

@inproceedings{ahmadian2024back,
  title={Back to basics: Revisiting REINFORCE-style optimization for learning from human feedback in LLMs},
  author={Ahmadian, Arash and Cremer, Chris and Gall{\'e}, Matthias and Fadaee, Marzieh and Kreutzer, Julia and Pietquin, Olivier and {\"U}st{\"u}n, Ahmet and Hooker, Sara},
  booktitle={Proceedings of the 62nd Annual Meeting of the Association for Computational Linguistics (Volume 1: Long Papers)},
  pages={12248--12267},
  year={2024}
}

@article{lewis2020retrieval,
  title={Retrieval-augmented generation for knowledge-intensive nlp tasks},
  author={Lewis, Patrick and Perez, Ethan and Piktus, Aleksandra and Petroni, Fabio and Karpukhin, Vladimir and Goyal, Naman and K{\"u}ttler, Heinrich and Lewis, Mike and Yih, Wen-tau and Rockt{\"a}schel, Tim and others},
  journal={Advances in neural information processing systems},
  volume={33},
  pages={9459--9474},
  year={2020}
}

@inproceedings{xi2025agentgym,
  title={Agentgym: Evaluating and training large language model-based agents across diverse environments},
  author={Xi, Zhiheng and Ding, Yiwen and Chen, Wenxiang and Hong, Boyang and Guo, Honglin and Wang, Junzhe and Guo, Xin and Yang, Dingwen and Liao, Chenyang and He, Wei and others},
  booktitle={Proceedings of the 63rd Annual Meeting of the Association for Computational Linguistics (Volume 1: Long Papers)},
  pages={27914--27961},
  year={2025}
}

@article{shridhar2020alfworld,
  title={Alfworld: Aligning text and embodied environments for interactive learning},
  author={Shridhar, Mohit and Yuan, Xingdi and C{\^o}t{\'e}, Marc-Alexandre and Bisk, Yonatan and Trischler, Adam and Hausknecht, Matthew},
  journal={arXiv preprint arXiv:2010.03768},
  year={2020}
}

@article{yao2022webshop,
  title={Webshop: Towards scalable real-world web interaction with grounded language agents},
  author={Yao, Shunyu and Chen, Howard and Yang, John and Narasimhan, Karthik},
  journal={Advances in Neural Information Processing Systems},
  volume={35},
  pages={20744--20757},
  year={2022}
}

@article{li2026skillsbench,
  title={SkillsBench: Benchmarking how well agent skills work across diverse tasks},
  author={Li, Xiangyi and Liu, Yimin and Chen, Wenbo and You, Bingran and Di, Zonglin and He, Yifeng and Zheng, Shenghan and Choe, Kyoung Whan and Sun, Jiankai and Wang, Shuyi and others},
  journal={arXiv preprint arXiv:2602.12670},
  year={2026}
}

@article{liu2026well,
  title={How well do agentic skills work in the wild: Benchmarking llm skill usage in realistic settings},
  author={Liu, Yujian and Ji, Jiabao and An, Li and Jaakkola, Tommi and Zhang, Yang and Chang, Shiyu},
  journal={arXiv preprint arXiv:2604.04323},
  year={2026}
}

@article{ouyang2022training,
  title={Training language models to follow instructions with human feedback},
  author={Ouyang, Long and Wu, Jeffrey and Jiang, Xu and Almeida, Diogo and Wainwright, Carroll and Mishkin, Pamela and Zhang, Chong and Agarwal, Sandhini and Slama, Katarina and Ray, Alex and others},
  journal={Advances in neural information processing systems},
  volume={35},
  pages={27730--27744},
  year={2022}
}

@inproceedings{min2026reflectcap,
  title={Reflectcap: Detailed image captioning with reflective memory},
  author={Min, Kyungmin and Kim, Minbeom and Lee, Kang-il and Yoon, Seunghyun and Jung, Kyomin},
  booktitle={European Conference on Computer Vision},
  pages={494--512},
  year={2026},
  organization={Springer}
}
\newpage
\appendix
\section{Implementation Details}
\label{sec:implementation}

We implement \bmem{} on the \texttt{verl-agent} codebase released with GiGPO \citep{feng2026group}.
The skill bank is fixed throughout training and evaluation.
We construct the banks with \modelname{Qwen3-235B-A22B} by extracting procedural skills from the ALFWorld and WebShop expert trajectories in AgentTraj-L \citep{xi2025agentgym},\footnote{\url{https://huggingface.co/datasets/AgentGym/AgentTraj-L}} using only trajectories from each benchmark's training tasks.
The resulting ALFWorld bank contains 174 skills and the WebShop bank 85, both indexed with \modelname{BGE-M3} over their descriptions.
Each query returns the top-$k$ skills with $k=3$.
As illustrated in Figure~\ref{fig:skill-examples}, each skill has a name, a description, and content.
The description states the situation in which the procedure was observed and is the text embedded for retrieval.
The content is the procedure itself, written as a condition followed by the actions that were taken; placeholders in braces stand for the object, receptacle, or search query of the source task.

\begin{figure*}[t]
  \centering
  \resizebox{\textwidth}{!}{\begingroup
\input{figures/palette}%
\colorlet{exInk}{bmInk}\colorlet{exMuted}{bmMuted}\colorlet{exRule}{bmRule}\colorlet{exMemory}{bmSkill}%
\providecommand{\qlb}[2]{\textcolor{#1}{\textbf{#2}}}%
\providecommand{\qsub}[1]{{\mdseries\fontsize{8}{10}\selectfont\color{exMuted}#1}}%
\begin{tikzpicture}[
  x=1cm,y=1cm,text=exInk,
  font=\sffamily\fontsize{8}{9.6}\selectfont,
  card/.style={anchor=north west,inner sep=5pt,align=left,rounded corners=4pt,line width=0.7pt,
    draw=exMemory!40,fill=exMemory!4,text width=8.5cm,
    font={\sffamily\fontsize{7.8}{9.3}\selectfont\hyphenpenalty=10000}},
  head/.style={anchor=north west,inner sep=0pt,font=\sffamily\bfseries\fontsize{8.6}{10}\selectfont}
]
\def\colL{0}\def\colR{9.2}\def\rowgap{-0.14}

\node[head] (ha) at (0,0) {(a) ALFWorld};
\node[card] (a1) at ($(ha.south west)+(\colL,\rowgap)$) {\qlb{exMemory}{Name}\quad\texttt{heat\_held\_object\_in\_microwave}\\[2pt]
  \qlb{exMemory}{Description}\\ Heat a held object using the microwave, handling the case where the microwave is initially closed.\\[2pt]
  \qlb{exMemory}{Content}\\ When you are holding \{obj\} and need to heat it: go to microwave 1; if the microwave 1 is closed, heat \{obj\} with microwave 1 (the action succeeds even if closed); then proceed. The object will be heated.};
\node[card] (a2) at ($(ha.south west)+(\colR,\rowgap)$) {\qlb{exMemory}{Name}\quad\texttt{locate\_object\_on\_countertops}\\[2pt]
  \qlb{exMemory}{Description}\\ Search countertops for an object after cabinets and drawers have been checked and object is not found.\\[2pt]
  \qlb{exMemory}{Content}\\ When the object is not found in any cabinet or drawer: go to countertop 1; look at contents; then go to countertop 2 and check its contents.};
\node[fit=(a1)(a2),inner sep=0pt] (ra) {};

\node[head] (hb) at ($(ra.south west)+(0,-0.42)$) {(b) WebShop};
\node[card] (b1) at ($(hb.south west)+(\colL,\rowgap)$) {\qlb{exMemory}{Name}\quad\texttt{buy\_bathing\_accessories\_open\_top\_result\_under\_cap}\\[2pt]
  \qlb{exMemory}{Description}\\ Buying bathing accessories when the request specifies ease of use, a long handle, dead skin exfoliation, and a price under a cap: the search, opening the top result on the first results page, and purchasing if the item matches the core function and price.\\[2pt]
  \qlb{exMemory}{Content}\\ When the request asks for easy-to-use bathing accessories with a long handle for dead skin and a price under \{cap\}: search[\{query\}] using the key phrases from the request including 'long handle', 'dead skin', and 'price < \{cap\}'. On the first results page, open the \#1 result with click[\{item\}] if its title suggests it meets the core purpose (e.g. exfoliating or scrubbing with a long handle) and its price is under \{cap\}; skip only if the price exceeds \{cap\} or the product is clearly unrelated (e.g. hair bonnets or bath pillows without scrubbing function). On the item page, proceed directly to click[Buy Now] without needing option selection if no specific options (like color or size) are requested.};
\node[card] (b2) at ($(hb.south west)+(\colR,\rowgap)$) {\qlb{exMemory}{Name}\quad\texttt{buy\_hdmi\_cables\_select\_options\_and\_purchase}\\[2pt]
  \qlb{exMemory}{Description}\\ Buying HDMI cables when the request specifies attributes, option values like color and size, and a price cap: the search, opening a result on the first results page, selecting options on the item page, and purchasing.\\[2pt]
  \qlb{exMemory}{Content}\\ When the request asks for HDMI cables with specific attributes, option values and a price under \{cap\}: search[\{query\}] using the exact words from the request including all attributes and desired option values (e.g. search[blu ray gold plated high speed heavy duty hdmi cable color:black braided size:10-pack price < 50.00]). On the first results page, click[\{item\}] on the first result whose title matches the product type and does not contradict the request (e.g. the product was opened because it mentioned 'Braided Cord \& Gold Connectors', 'High-Speed HDMI', and 'Blu-ray', and was under \$50). On the item page, click[\{option\}] for each required value exactly as labeled (e.g. click[10-pack], then click[black braided]), then click[Buy Now] to complete the purchase.};
\end{tikzpicture}
\endgroup}
  \caption{\textbf{Examples of a skill bank.}
  Two entries from each bank, each showing the name, the description used for retrieval, and the content that is adapted at run time.}
  \label{fig:skill-examples}
\end{figure*}

\begin{table*}[t]
  \centering
  \small
  \setlength{\tabcolsep}{3pt}
  \setlength{\aboverulesep}{0pt}\setlength{\belowrulesep}{0pt}
  \renewcommand{\arraystretch}{1.2}
  \begin{tabular}{@{}l@{\hspace{8pt}}lcccccc>{\columncolor{avgbg}}c>{\columncolor{avgbg}[\tabcolsep][0pt]}c@{}}
    \toprule
    & & \multicolumn{2}{c}{\modelname{GPT-6-luna}} & \multicolumn{2}{c}{\modelname{Qwen3-235B-A22B}} & \multicolumn{2}{c}{\begin{tabular}{@{}c@{}}\modelname{Qwen2.5-7B}\\(Finetuned)\end{tabular}} & \multicolumn{2}{>{\columncolor{avgbg}[\tabcolsep][0pt]}c@{}}{Average} \\
    \cmidrule(lr){3-4}\cmidrule(lr){5-6}\cmidrule(lr){7-8}\cmidrule(lr){9-10}
    & Method & SR (\%) $\uparrow$ & Steps $\downarrow$ & SR (\%) $\uparrow$ & Steps $\downarrow$ & SR (\%) $\uparrow$ & Steps $\downarrow$ & SR (\%) $\uparrow$ & Steps $\downarrow$ \\
    \midrule
    \multirow{3}{*}[-1.4pt]{\textbf{ALFWorld}}
    & w/o adaptation & \textbf{93.6} & 16.2 & \underline{71.4} & 26.3 & 72.9 & 24.9 & \underline{79.3} & 22.5 \\
    & w/o belief conditioning & 88.6 & 18.8 & 70.0 & 26.5 & \underline{77.9} & 24.4 & 78.8 & 23.2 \\
    \cmidrule[\lightrulewidth]{2-10}
    & \bmem{} (full) & \underline{90.7} & 17.8 & \textbf{72.9} & 25.9 & \textbf{82.9} & 20.2 & \textbf{82.1} & 21.3 \\
    \midrule
    \multirow{3}{*}[-1.4pt]{\textbf{WebShop}}
    & w/o adaptation & \underline{33.6} & 12.1 & 16.4 & 12.8 & \underline{39.2} & 10.1 & \underline{29.7} & 11.7 \\
    & w/o belief conditioning & 23.2 & 12.9 & \underline{18.4} & 12.4 & 33.6 & 10.9 & 25.1 & 12.1 \\
    \cmidrule[\lightrulewidth]{2-10}
    & \bmem{} (full) & \textbf{36.8} & 11.6 & \textbf{21.2} & 12.1 & \textbf{42.8} & 8.5 & \textbf{33.6} & 10.8 \\
    \bottomrule
  \end{tabular}
  \caption{\textbf{Per-model results of the component ablations} (Table~\ref{tab:framework-ablation}).
  Same protocol as Table~\ref{tab:framework}.
  Average (shaded) is the unweighted mean across the three models.
  The Finetuned column uses a separately trained student per variant.
  Bold and underline mark the best and second-best SR in each column within each environment.}
  \label{tab:framework-ablation-full}
\end{table*}

For a fair comparison and following prior work \citep{feng2026group}, the interaction context of every method is limited to the two most recent turns.
Policy responses are sampled at temperature 0.4, and an episode ends on success or after 50 environment actions on ALFWorld and 15 on WebShop.
Skill adaptation is a separate call with its own instruction, and a query triggers adaptation over the task, the current observation, the admissible actions, the belief, and all retrieved skills jointly.

\subsection{Framework Evaluation and Finetuning}
We run \modelname{GPT-6-luna} with low reasoning effort and \modelname{Qwen3-235B-A22B-2507} through their APIs, and train and run \modelname{Qwen2.5-7B-Instruct} locally on two H200 GPUs.

To match the training budget across the finetuned \modelname{Qwen2.5-7B-Instruct} models in Table~\ref{tab:framework}, every method collects \modelname{GPT-6-luna} demonstrations from the same 200 source training tasks (ALFWorld games or WebShop goals), separately for each condition.
Only successful, protocol-conforming episodes are retained, and skill-adaptation responses are also supervised where applicable.
To avoid overfitting to the tasks and to tune the model only enough to follow each framework's protocol, every model is trained for the same 100 steps with batch size 16, learning rate $10^{-5}$, cosine scheduling, warmup ratio $0.1$, and maximum sequence length 4096.

Table~\ref{tab:demo-counts} lists, for ALFWorld, the number of source games the teacher solves under each method and the number of episodes retained after the protocol-conformance filter.
Under this identical 200-task collection budget, \bmem{} yields more effective supervised finetuning and higher final performance, which is a further practical advantage of the framework.

\begin{table}[t]
  \centering
  \small
  \setlength{\tabcolsep}{5pt}
  \renewcommand{\arraystretch}{1.2}
  \begin{tabular}{@{}lcc@{}}
    \toprule
    Method & Teacher successes & Retained \\
    \midrule
    ReAct & 111 & 101 \\
    ExpRAG & 136 & 118 \\
    ReMem & 124 & 111 \\
    MemHarness & 154 & 136 \\
    \midrule
    \bmem{} (full) & 171 & 130 \\
    \bottomrule
  \end{tabular}
  \caption{\textbf{Finetuning demonstrations on ALFWorld.}
  Successful \modelname{GPT-6-luna} episodes on the 200 source training games under each method, and the episodes retained after protocol-conformance filtering.}
  \label{tab:demo-counts}
\end{table}

On both ALFWorld and WebShop, every framework evaluation follows the official evaluation protocol of the benchmark \citep{shridhar2020alfworld,yao2022webshop}.

\paragraph{Baseline configurations.}
ExpRAG and ReMem follow the experience-retrieval and memory-refinement designs of Evo-Memory \citep{wei2025evo}, with writes to the skill bank disabled.
MemHarness uses its released memory bank; Appendix~\ref{sec:shared-bank} compares all methods on this bank.

\subsection{Ablation Study Details}
\paragraph{Per-Model Results.}
\label{sec:ablation-full}
Table~\ref{tab:framework-ablation-full} lists the per-model results behind the averages in Table~\ref{tab:framework-ablation}.
The gain from belief-grounded adaptation is largest for the finetuned \modelname{Qwen2.5-7B}, which exceeds the better ablation by 5.0 points on ALFWorld and 3.6 points on WebShop and also takes the fewest steps on ALFWorld, while the differences for the two prompted models are smaller.

\paragraph{Inference Cost.}
\label{sec:cost-details}
Table~\ref{tab:cost} reports the inference cost behind the comparison in Section~\ref{sec:cost}, measured on the episodes of the finetuned \modelname{Qwen2.5-7B} agents in Table~\ref{tab:framework}.
Tokens count the prompt and generated tokens of every policy call and skill-adaptation call, and TFLOPs are the forward-pass FLOPs of \modelname{Qwen2.5-7B} for these tokens, counted as twice the number of non-embedding parameters per token plus the language-model head for generated tokens and the attention term, without prefix caching.
Retrieval, which embeds one short query per call to the bank, is not counted.
\bmem{} makes 24.1 policy calls and 4.1 skill-adaptation calls per episode, and the adaptation calls account for 14\% of its compute.
The agent without adaptation makes 27.0 policy calls per episode, since its episodes are longer, and feeds them 3.0k more prompt tokens in total.
The two nearly cancel, which leaves the cost per episode within 2\%.

\begin{table}[t]
  \centering
  \small
  \setlength{\tabcolsep}{4pt}
  \renewcommand{\arraystretch}{1.2}
  \begin{tabular}{@{}lccc@{}}
    \toprule
    & w/o adaptation & \bmem{} & Change \\
    \midrule
    SR (\%) $\uparrow$ & 72.9 & 82.9 & $+10.0$ \\
    Steps $\downarrow$ & 24.9 & 20.2 & $-19\%$ \\
    Tokens & 28.5k & 29.1k & $+2\%$ \\
    TFLOPs & 382 & 390 & $+2\%$ \\
    \bottomrule
  \end{tabular}
  \caption{\textbf{Inference cost of skill adaptation.}
  Finetuned \modelname{Qwen2.5-7B} on ALFWorld.
  Steps, tokens, and forward-pass TFLOPs are averaged over all episodes.
  Changes are relative to w/o adaptation.}
  \label{tab:cost}
\end{table}

\subsection{RL Configuration and Credit Assignment}
\label{sec:rl-details}
Table~\ref{tab:rl-config} lists the GRPO configuration, which is shared by ALFWorld and WebShop.
The ALFWorld runs start from a two-epoch finetuned \bmem{} checkpoint and the WebShop run from the finetuned \bmem{} model of Table~\ref{tab:framework}; all runs use full-parameter training on two H200 GPUs.
Task success receives a return of 10 and failure 0, with a format score weighted by $0.1$ and a penalty of $0.1$ for invalid actions.
The format score neither requires retrieval nor limits the number of queries, and a valid query is not counted as an invalid action.
The episode return is attached to the final token of each policy response.

\begin{table}[t]
  \centering
  \small
  \setlength{\tabcolsep}{3pt}
  \renewcommand{\arraystretch}{1.2}
  \begin{tabular}{@{}lc@{}}
    \toprule
    Hyperparameter & Value \\
    \midrule
    Task groups per iteration & 16 \\
    Rollouts per task ($G$) & 8 \\
    Rollout temperature & 1.0 \\
    Learning rate & $10^{-6}$ \\
    Minibatch / microbatch & 256 / 16 \\
    Clip range $\epsilon$ & 0.2 \\
    KL coefficient $\beta$ & 0.01 \\
    Entropy coefficient & 0.001 \\
    Dual-clip factor & 3 \\
    Gradient-norm clipping & 1.0 \\
    \bottomrule
  \end{tabular}
  \caption{\textbf{GRPO training configuration} shared by ALFWorld and WebShop.
  Minibatch and microbatch sizes are in policy response rows, and the microbatch is per GPU.
  The KL term uses a low-variance sampled estimator.}
  \label{tab:rl-config}
\end{table}

The run with the query penalty uses Eq.~\ref{eq:query-range} with $\lambda=1$, $n_{\min}=2$, and $n_{\max}=5$.
Each skill-adaptation response receives the mean advantage of the agent responses in its trajectory, and agent and skill-adaptation responses are pooled into the same token-mean update.
\begin{table*}[t]
  \centering
  \small
  \setlength{\tabcolsep}{6pt}
  \setlength{\aboverulesep}{0pt}\setlength{\belowrulesep}{0pt}
  \renewcommand{\arraystretch}{1.2}
  \begin{tabular}{@{}lccc>{\columncolor{avgbg}[\tabcolsep][0pt]}c@{}}
    \toprule
    Method & \modelname{GPT-6-luna} & \modelname{Qwen3-235B-A22B} & \modelname{Qwen2.5-7B} (Finetuned) & Average \\
    \midrule
    ExpRAG & \underline{90.0} & \underline{69.3} & 80.0 & \underline{79.8} \\
    ReMem & 81.4 & 67.9 & \underline{86.4} & 78.6 \\
    MemHarness & 82.1 & 52.9 & 70.7 & 68.6 \\
    \midrule
    \bmem{} (ours) & \textbf{93.6} & \textbf{77.1} & \textbf{88.6} & \textbf{86.4} \\
    \bottomrule
  \end{tabular}
  \caption{\textbf{Framework comparison on a shared skill bank.}
  ALFWorld success rate (\%) when every method uses the released MemHarness bank.
  The MemHarness row is the same as in Table~\ref{tab:framework}, where it already uses this bank.
  Average (shaded) is the unweighted mean over the three models.
  Bold / underline mark the best / second-best SR in each column.}
  \label{tab:shared-bank}
\end{table*}

\section{Additional Experiments}
\label{sec:additional}

\subsection{Framework Comparison on a Shared Skill Bank}
\label{sec:shared-bank}
In Table~\ref{tab:framework}, ExpRAG, ReMem, and \bmem{} use our skill bank, while MemHarness uses its released bank.
To compare all methods on a single bank, we evaluate ExpRAG, ReMem, and \bmem{} on the same 140 ALFWorld games with the released MemHarness bank in place of ours.
As Table~\ref{tab:shared-bank} shows, \bmem{} again achieves the highest success rate for all three models, with an average of 86.4\% against 79.8\% for the best baseline.

\subsection{RL Baselines with Supervised Warm-Up}
\label{sec:sft-warmup}
Among the comparison methods in Table~\ref{tab:main}, the skill- and memory-based methods SkillRL and MemHarness already include a supervised warm-up stage on trajectories in their original papers, as \bmem{} does, whereas the RL-only baselines such as GRPO and GiGPO start RL directly from the pretrained model.
To compare under a matched initialization, we cold-start \modelname{Qwen2.5-7B-Instruct} with supervised finetuning on successful \modelname{GPT-6-luna} ReAct trajectories from the same training tasks, and then train it with GRPO and GiGPO under the same RL setup on ALFWorld.
As Table~\ref{tab:sft-warmup} shows, the warm-up raises the average success rate of GRPO from 77.6\% to 89.3\% and that of GiGPO from 90.8\% to 92.1\%.
Even with a matched warm-up, \bmem{} outperforms both at 98.8\%.

\begin{table}[t]
  \centering
  \small
  \setlength{\tabcolsep}{5pt}
  \renewcommand{\arraystretch}{1.2}
  \begin{tabular}{@{}lcc@{}}
    \toprule
    Method & w/o warm-up & w/ warm-up \\
    \midrule
    GRPO & 77.6 & 89.3 \\
    GiGPO & 90.8 & 92.1 \\
    \midrule
    \bmem{} (ours) & -- & \textbf{98.8} \\
    \bottomrule
  \end{tabular}
  \caption{\textbf{RL baselines with a supervised warm-up.}
  Average ALFWorld success rate (\%) of \modelname{Qwen2.5-7B-Instruct}.
  Results without warm-up are those of Table~\ref{tab:main}.
  GRPO and GiGPO are warmed up on \modelname{GPT-6-luna} ReAct demonstrations and \bmem{} on \bmem{} demonstrations.}
  \label{tab:sft-warmup}
\end{table}

\section{Further Analysis}
\label{sec:qualitative}

\paragraph{Repeated and infeasible actions.}
Table~\ref{tab:qual-actions} compares the \bmem{} ablations of Table~\ref{tab:framework-ablation} on repeated and infeasible actions, averaged over the three models.
Since all three variants keep the belief, the table reflects only how retrieved skills are handled.
With belief-grounded adaptation, the agent repeats fewer actions, 17.9\% against 18.4\% and 20.4\%, and takes fewer infeasible actions, 4.6\% against 7.4\% and 8.9\%.

\begin{table}[t]
  \centering
  \small
  \setlength{\tabcolsep}{6pt}
  \renewcommand{\arraystretch}{1.2}
  \begin{tabular}{@{}l@{\hspace{10pt}}lc@{}}
    \toprule
    & Method & Rate (\%) \\
    \midrule
    \multirow{3}{*}{Repeated action} & w/o adaptation & 18.4 \\
    & w/o belief conditioning & 20.4 \\
    \cmidrule[\lightrulewidth]{2-3}
    & \bmem{} (full) & 17.9 \\
    \midrule
    \multirow{3}{*}{Infeasible action} & w/o adaptation & 7.4 \\
    & w/o belief conditioning & 8.9 \\
    \cmidrule[\lightrulewidth]{2-3}
    & \bmem{} (full) & 4.6 \\
    \bottomrule
  \end{tabular}
  \caption{\textbf{Repeated and infeasible actions of the \bmem{} ablations.}
  Percentage of all environment actions on the 140 ALFWorld ID games, averaged over the three models.
  A repeated action is one already taken earlier in the episode, and an infeasible action is one not in the admissible list, to which the environment answers ``Nothing happens.''
  All variants keep the agent's belief.}
  \label{tab:qual-actions}
\end{table}

\subsection{Examples of \bmem{}}
\label{sec:qual-examples}
\begin{figure*}[p]
  \centering
  \resizebox{\textwidth}{!}{\begingroup\input{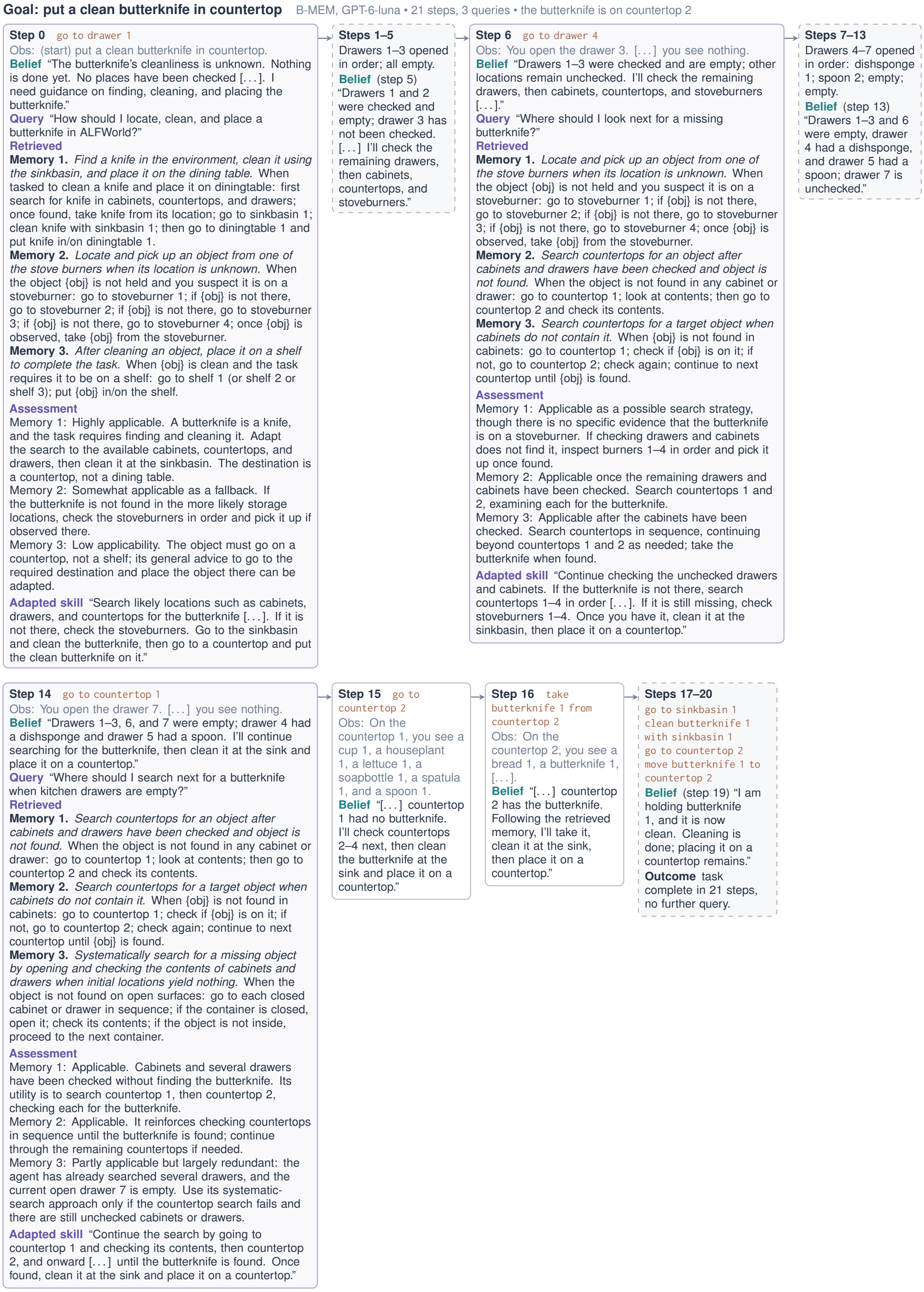}%
\begin{tikzpicture}[qualpic]
\node[head] (h) at (0,0) {Goal: put a clean butterknife in countertop\quad\qsub{B-MEM, GPT-6-luna\;\textbullet\;21 steps, 3 queries\;\textbullet\;the butterknife is on countertop 2}};
\node[qcard,text width=6.6cm] (s0) at ($(h.south west)+(0,-0.14)$) {\qstep{Step 0}{go to drawer 1}\\[1pt]
  \qobs{(start) put a clean butterknife in countertop.}\\
  \qbel{``The butterknife's cleanliness is unknown. Nothing is done yet. No places have been checked [\ldots]. I need guidance on finding, cleaning, and placing the butterknife.''}\\
  \qq{``How should I locate, clean, and place a butterknife in ALFWorld?''}\\
  \qlb{exMemory}{Retrieved}\\
  \textbf{Memory 1.} \textit{Find a knife in the environment, clean it using the sinkbasin, and place it on the dining table.} When tasked to clean a knife and place it on diningtable: first search for knife in cabinets, countertops, and drawers; once found, take knife from its location; go to sinkbasin 1; clean knife with sinkbasin 1; then go to diningtable 1 and put knife in/on diningtable 1.\\
  \textbf{Memory 2.} \textit{Locate and pick up an object from one of the stove burners when its location is unknown.} When the object \{obj\} is not held and you suspect it is on a stoveburner: go to stoveburner 1; if \{obj\} is not there, go to stoveburner 2; if \{obj\} is not there, go to stoveburner 3; if \{obj\} is not there, go to stoveburner 4; once \{obj\} is observed, take \{obj\} from the stoveburner.\\
  \textbf{Memory 3.} \textit{After cleaning an object, place it on a shelf to complete the task.} When \{obj\} is clean and the task requires it to be on a shelf: go to shelf 1 (or shelf 2 or shelf 3); put \{obj\} in/on the shelf.\\[2pt]
  \qlb{exMemory}{Assessment}\\
  Memory 1: Highly applicable. A butterknife is a knife, and the task requires finding and cleaning it. Adapt the search to the available cabinets, countertops, and drawers, then clean it at the sinkbasin. The destination is a countertop, not a dining table.\\
  Memory 2: Somewhat applicable as a fallback. If the butterknife is not found in the more likely storage locations, check the stoveburners in order and pick it up if observed there.\\
  Memory 3: Low applicability. The object must go on a countertop, not a shelf; its general advice to go to the required destination and place the object there can be adapted.\\[2pt]
  \qad{``Search likely locations such as cabinets, drawers, and countertops for the butterknife [\ldots]. If it is not there, check the stoveburners. Go to the sinkbasin and clean the butterknife, then go to a countertop and put the clean butterknife on it.''}};
\node[run,text width=2.4cm] (s1) at ($(s0.north east)+(\cgap,0)$) {\textbf{Steps 1--5}\\[1pt]
  Drawers 1--3 opened in order; all empty.\\[1pt]
  \qbel{(step 5) ``Drawers 1 and 2 were checked and empty; drawer 3 has not been checked. [\ldots] I'll check the remaining drawers, then cabinets, countertops, and stoveburners.''}};
\node[qcard,text width=6.6cm] (s6) at ($(s1.north east)+(\cgap,0)$) {\qstep{Step 6}{go to drawer 4}\\[1pt]
  \qobs{You open the drawer 3. [\ldots] you see nothing.}\\
  \qbel{``Drawers 1--3 were checked and are empty; other locations remain unchecked. I'll check the remaining drawers, then cabinets, countertops, and stoveburners [\ldots].''}\\
  \qq{``Where should I look next for a missing butterknife?''}\\
  \qlb{exMemory}{Retrieved}\\
  \textbf{Memory 1.} \textit{Locate and pick up an object from one of the stove burners when its location is unknown.} When the object \{obj\} is not held and you suspect it is on a stoveburner: go to stoveburner 1; if \{obj\} is not there, go to stoveburner 2; if \{obj\} is not there, go to stoveburner 3; if \{obj\} is not there, go to stoveburner 4; once \{obj\} is observed, take \{obj\} from the stoveburner.\\
  \textbf{Memory 2.} \textit{Search countertops for an object after cabinets and drawers have been checked and object is not found.} When the object is not found in any cabinet or drawer: go to countertop 1; look at contents; then go to countertop 2 and check its contents.\\
  \textbf{Memory 3.} \textit{Search countertops for a target object when cabinets do not contain it.} When \{obj\} is not found in cabinets: go to countertop 1; check if \{obj\} is on it; if not, go to countertop 2; check again; continue to next countertop until \{obj\} is found.\\[2pt]
  \qlb{exMemory}{Assessment}\\
  Memory 1: Applicable as a possible search strategy, though there is no specific evidence that the butterknife is on a stoveburner. If checking drawers and cabinets does not find it, inspect burners 1--4 in order and pick it up once found.\\
  Memory 2: Applicable once the remaining drawers and cabinets have been checked. Search countertops 1 and 2, examining each for the butterknife.\\
  Memory 3: Applicable after the cabinets have been checked. Search countertops in sequence, continuing beyond countertops 1 and 2 as needed; take the butterknife when found.\\[2pt]
  \qad{``Continue checking the unchecked drawers and cabinets. If the butterknife is not there, search countertops 1--4 in order [\ldots]. If it is still missing, check stoveburners 1--4. Once you have it, clean it at the sinkbasin, then place it on a countertop.''}};
\node[run,text width=2.4cm] (s7) at ($(s6.north east)+(\cgap,0)$) {\textbf{Steps 7--13}\\[1pt]
  Drawers 4--7 opened in order: dishsponge 1; spoon 2; empty; empty.\\[1pt]
  \qbel{(step 13) ``Drawers 1--3 and 6 were empty, drawer 4 had a dishsponge, and drawer 5 had a spoon; drawer 7 is unchecked.''}};
\qarrow{s0}{s1}\qarrow{s1}{s6}\qarrow{s6}{s7}
\node[fit=(s0)(s1)(s6)(s7),inner sep=0pt] (r1) {};
\node[qcard,text width=6.6cm] (s14) at ($(r1.south west)+(0,-0.3)$) {\qstep{Step 14}{go to countertop 1}\\[1pt]
  \qobs{You open the drawer 7. [\ldots] you see nothing.}\\
  \qbel{``Drawers 1--3, 6, and 7 were empty; drawer 4 had a dishsponge and drawer 5 had a spoon. I'll continue searching for the butterknife, then clean it at the sink and place it on a countertop.''}\\
  \qq{``Where should I search next for a butterknife when kitchen drawers are empty?''}\\
  \qlb{exMemory}{Retrieved}\\
  \textbf{Memory 1.} \textit{Search countertops for an object after cabinets and drawers have been checked and object is not found.} When the object is not found in any cabinet or drawer: go to countertop 1; look at contents; then go to countertop 2 and check its contents.\\
  \textbf{Memory 2.} \textit{Search countertops for a target object when cabinets do not contain it.} When \{obj\} is not found in cabinets: go to countertop 1; check if \{obj\} is on it; if not, go to countertop 2; check again; continue to next countertop until \{obj\} is found.\\
  \textbf{Memory 3.} \textit{Systematically search for a missing object by opening and checking the contents of cabinets and drawers when initial locations yield nothing.} When the object is not found on open surfaces: go to each closed cabinet or drawer in sequence; if the container is closed, open it; check its contents; if the object is not inside, proceed to the next container.\\[2pt]
  \qlb{exMemory}{Assessment}\\
  Memory 1: Applicable. Cabinets and several drawers have been checked without finding the butterknife. Its utility is to search countertop 1, then countertop 2, checking each for the butterknife.\\
  Memory 2: Applicable. It reinforces checking countertops in sequence until the butterknife is found; continue through the remaining countertops if needed.\\
  Memory 3: Partly applicable but largely redundant: the agent has already searched several drawers, and the current open drawer 7 is empty. Use its systematic-search approach only if the countertop search fails and there are still unchecked cabinets or drawers.\\[2pt]
  \qad{``Continue the search by going to countertop 1 and checking its contents, then countertop 2, and onward [\ldots] until the butterknife is found. Once found, clean it at the sink and place it on a countertop.''}};
\node[card,text width=2.75cm] (s15) at ($(s14.north east)+(\cgap,0)$) {\qstep{Step 15}{go to countertop 2}\\[1pt]
  \qobs{On the countertop 1, you see a cup 1, a houseplant 1, a lettuce 1, a soapbottle 1, a spatula 1, and a spoon 1.}\\
  \qbel{``[\ldots] countertop 1 had no butterknife. I'll check countertops 2--4 next, then clean the butterknife at the sink and place it on a countertop.''}};
\node[card,text width=2.75cm] (s16) at ($(s15.north east)+(\cgap,0)$) {\qstep{Step 16}{take butterknife 1 from countertop 2}\\[1pt]
  \qobs{On the countertop 2, you see a bread 1, a butterknife 1, [\ldots].}\\
  \qbel{``[\ldots] countertop 2 has the butterknife. Following the retrieved memory, I'll take it, clean it at the sink, then place it on a countertop.''}};
\node[run,text width=2.75cm] (s17) at ($(s16.north east)+(\cgap,0)$) {\textbf{Steps 17--20}\\[1pt]
  \textcolor{exAction}{\texttt{go to sinkbasin 1}}\\ \textcolor{exAction}{\texttt{clean butterknife 1 with sinkbasin 1}}\\ \textcolor{exAction}{\texttt{go to countertop 2}}\\ \textcolor{exAction}{\texttt{move butterknife 1 to countertop 2}}\\[1pt]
  \qbel{(step 19) ``I am holding butterknife 1, and it is now clean. Cleaning is done; placing it on a countertop remains.''}\\[1pt]
  \textbf{Outcome}\enspace task complete in 21 steps, no further query.};
\qarrow{s14}{s15}\qarrow{s15}{s16}\qarrow{s16}{s17}
\end{tikzpicture}
\endgroup}
  \caption{\textbf{Episode of \bmem{} with \modelname{GPT-6-luna}: \emph{put a clean butterknife in countertop}.}
  Cards are environment steps in order, left to right and top to bottom. Purple cards are steps with a query, and dashed cards compress routine steps.
  Retrieved skills and assessments are shown in full, and other quotes are model outputs, shortened.
  The countertop skill retrieved at steps 6 and 14 is judged against the belief, which makes it not yet applicable at step 6 and applicable at step 14.}
  \label{fig:qual-knife}
\end{figure*}

\begin{figure*}[p]
  \centering
  \resizebox{\textwidth}{!}{\begingroup\input{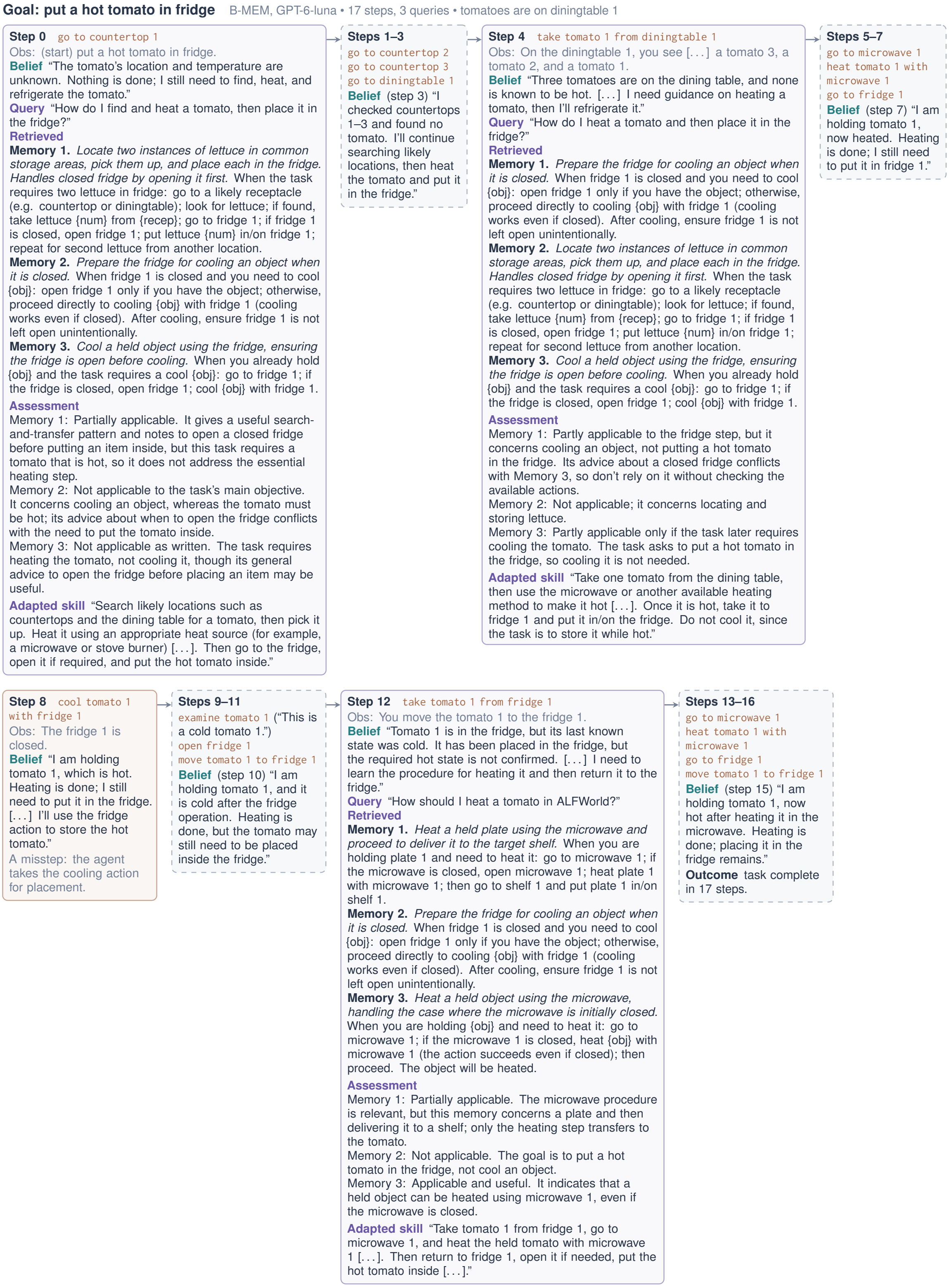}%
\begin{tikzpicture}[qualpic]
\node[head] (h) at (0,0) {Goal: put a hot tomato in fridge\quad\qsub{B-MEM, GPT-6-luna\;\textbullet\;17 steps, 3 queries\;\textbullet\;tomatoes are on diningtable 1}};
\node[qcard,text width=6.6cm] (s0) at ($(h.south west)+(0,-0.14)$) {\qstep{Step 0}{go to countertop 1}\\[1pt]
  \qobs{(start) put a hot tomato in fridge.}\\
  \qbel{``The tomato's location and temperature are unknown. Nothing is done; I still need to find, heat, and refrigerate the tomato.''}\\
  \qq{``How do I find and heat a tomato, then place it in the fridge?''}\\
  \qlb{exMemory}{Retrieved}\\
  \textbf{Memory 1.} \textit{Locate two instances of lettuce in common storage areas, pick them up, and place each in the fridge. Handles closed fridge by opening it first.} When the task requires two lettuce in fridge: go to a likely receptacle (e.g. countertop or diningtable); look for lettuce; if found, take lettuce \{num\} from \{recep\}; go to fridge 1; if fridge 1 is closed, open fridge 1; put lettuce \{num\} in/on fridge 1; repeat for second lettuce from another location.\\
  \textbf{Memory 2.} \textit{Prepare the fridge for cooling an object when it is closed.} When fridge 1 is closed and you need to cool \{obj\}: open fridge 1 only if you have the object; otherwise, proceed directly to cooling \{obj\} with fridge 1 (cooling works even if closed). After cooling, ensure fridge 1 is not left open unintentionally.\\
  \textbf{Memory 3.} \textit{Cool a held object using the fridge, ensuring the fridge is open before cooling.} When you already hold \{obj\} and the task requires a cool \{obj\}: go to fridge 1; if the fridge is closed, open fridge 1; cool \{obj\} with fridge 1.\\[2pt]
  \qlb{exMemory}{Assessment}\\
  Memory 1: Partially applicable. It gives a useful search-and-transfer pattern and notes to open a closed fridge before putting an item inside, but this task requires a tomato that is hot, so it does not address the essential heating step.\\
  Memory 2: Not applicable to the task's main objective. It concerns cooling an object, whereas the tomato must be hot; its advice about when to open the fridge conflicts with the need to put the tomato inside.\\
  Memory 3: Not applicable as written. The task requires heating the tomato, not cooling it, though its general advice to open the fridge before placing an item may be useful.\\[2pt]
  \qad{``Search likely locations such as countertops and the dining table for a tomato, then pick it up. Heat it using an appropriate heat source (for example, a microwave or stove burner) [\ldots]. Then go to the fridge, open it if required, and put the hot tomato inside.''}};
\node[run,text width=2.4cm] (s1) at ($(s0.north east)+(\cgap,0)$) {\textbf{Steps 1--3}\\[1pt]
  \textcolor{exAction}{\texttt{go to countertop 2}}\\ \textcolor{exAction}{\texttt{go to countertop 3}}\\ \textcolor{exAction}{\texttt{go to diningtable 1}}\\[1pt]
  \qbel{(step 3) ``I checked countertops 1--3 and found no tomato. I'll continue searching likely locations, then heat the tomato and put it in the fridge.''}};
\node[qcard,text width=6.6cm] (s4) at ($(s1.north east)+(\cgap,0)$) {\qstep{Step 4}{take tomato 1 from diningtable 1}\\[1pt]
  \qobs{On the diningtable 1, you see [\ldots] a tomato 3, a tomato 2, and a tomato 1.}\\
  \qbel{``Three tomatoes are on the dining table, and none is known to be hot. [\ldots] I need guidance on heating a tomato, then I'll refrigerate it.''}\\
  \qq{``How do I heat a tomato and then place it in the fridge?''}\\
  \qlb{exMemory}{Retrieved}\\
  \textbf{Memory 1.} \textit{Prepare the fridge for cooling an object when it is closed.} When fridge 1 is closed and you need to cool \{obj\}: open fridge 1 only if you have the object; otherwise, proceed directly to cooling \{obj\} with fridge 1 (cooling works even if closed). After cooling, ensure fridge 1 is not left open unintentionally.\\
  \textbf{Memory 2.} \textit{Locate two instances of lettuce in common storage areas, pick them up, and place each in the fridge. Handles closed fridge by opening it first.} When the task requires two lettuce in fridge: go to a likely receptacle (e.g. countertop or diningtable); look for lettuce; if found, take lettuce \{num\} from \{recep\}; go to fridge 1; if fridge 1 is closed, open fridge 1; put lettuce \{num\} in/on fridge 1; repeat for second lettuce from another location.\\
  \textbf{Memory 3.} \textit{Cool a held object using the fridge, ensuring the fridge is open before cooling.} When you already hold \{obj\} and the task requires a cool \{obj\}: go to fridge 1; if the fridge is closed, open fridge 1; cool \{obj\} with fridge 1.\\[2pt]
  \qlb{exMemory}{Assessment}\\
  Memory 1: Partly applicable to the fridge step, but it concerns cooling an object, not putting a hot tomato in the fridge. Its advice about a closed fridge conflicts with Memory 3, so don't rely on it without checking the available actions.\\
  Memory 2: Not applicable; it concerns locating and storing lettuce.\\
  Memory 3: Partly applicable only if the task later requires cooling the tomato. The task asks to put a hot tomato in the fridge, so cooling it is not needed.\\[2pt]
  \qad{``Take one tomato from the dining table, then use the microwave or another available heating method to make it hot [\ldots]. Once it is hot, take it to fridge 1 and put it in/on the fridge. Do not cool it, since the task is to store it while hot.''}};
\node[run,text width=2.4cm] (s5) at ($(s4.north east)+(\cgap,0)$) {\textbf{Steps 5--7}\\[1pt]
  \textcolor{exAction}{\texttt{go to microwave 1}}\\ \textcolor{exAction}{\texttt{heat tomato 1 with microwave 1}}\\ \textcolor{exAction}{\texttt{go to fridge 1}}\\[1pt]
  \qbel{(step 7) ``I am holding tomato 1, now heated. Heating is done; I still need to put it in fridge 1.''}};
\qarrow{s0}{s1}\qarrow{s1}{s4}\qarrow{s4}{s5}
\node[fit=(s0)(s1)(s4)(s5),inner sep=0pt] (r1) {};
\node[miss,text width=3.0cm] (s8) at ($(r1.south west)+(0,-0.3)$) {\qstep{Step 8}{cool tomato 1 with fridge 1}\\[1pt]
  \qobs{The fridge 1 is closed.}\\
  \qbel{``I am holding tomato 1, which is hot. Heating is done; I still need to put it in the fridge. [\ldots] I'll use the fridge action to store the hot tomato.''}\\[1pt]
  \qsub{A misstep: the agent takes the cooling action for placement.}};
\node[run,text width=3.0cm] (s9) at ($(s8.north east)+(\cgap,0)$) {\textbf{Steps 9--11}\\[1pt]
  \textcolor{exAction}{\texttt{examine tomato 1}} (``This is a cold tomato 1.'')\\ \textcolor{exAction}{\texttt{open fridge 1}}\\ \textcolor{exAction}{\texttt{move tomato 1 to fridge 1}}\\[1pt]
  \qbel{(step 10) ``I am holding tomato 1, and it is cold after the fridge operation. Heating is done, but the tomato may still need to be placed inside the fridge.''}};
\node[qcard,text width=6.6cm] (s12) at ($(s9.north east)+(\cgap,0)$) {\qstep{Step 12}{take tomato 1 from fridge 1}\\[1pt]
  \qobs{You move the tomato 1 to the fridge 1.}\\
  \qbel{``Tomato 1 is in the fridge, but its last known state was cold. It has been placed in the fridge, but the required hot state is not confirmed. [\ldots] I need to learn the procedure for heating it and then return it to the fridge.''}\\
  \qq{``How should I heat a tomato in ALFWorld?''}\\
  \qlb{exMemory}{Retrieved}\\
  \textbf{Memory 1.} \textit{Heat a held plate using the microwave and proceed to deliver it to the target shelf.} When you are holding plate 1 and need to heat it: go to microwave 1; if the microwave is closed, open microwave 1; heat plate 1 with microwave 1; then go to shelf 1 and put plate 1 in/on shelf 1.\\
  \textbf{Memory 2.} \textit{Prepare the fridge for cooling an object when it is closed.} When fridge 1 is closed and you need to cool \{obj\}: open fridge 1 only if you have the object; otherwise, proceed directly to cooling \{obj\} with fridge 1 (cooling works even if closed). After cooling, ensure fridge 1 is not left open unintentionally.\\
  \textbf{Memory 3.} \textit{Heat a held object using the microwave, handling the case where the microwave is initially closed.} When you are holding \{obj\} and need to heat it: go to microwave 1; if the microwave 1 is closed, heat \{obj\} with microwave 1 (the action succeeds even if closed); then proceed. The object will be heated.\\[2pt]
  \qlb{exMemory}{Assessment}\\
  Memory 1: Partially applicable. The microwave procedure is relevant, but this memory concerns a plate and then delivering it to a shelf; only the heating step transfers to the tomato.\\
  Memory 2: Not applicable. The goal is to put a hot tomato in the fridge, not cool an object.\\
  Memory 3: Applicable and useful. It indicates that a held object can be heated using microwave 1, even if the microwave is closed.\\[2pt]
  \qad{``Take tomato 1 from fridge 1, go to microwave 1, and heat the held tomato with microwave 1 [\ldots]. Then return to fridge 1, open it if needed, put the hot tomato inside [\ldots].''}};
\node[run,text width=3.0cm] (s13) at ($(s12.north east)+(\cgap,0)$) {\textbf{Steps 13--16}\\[1pt]
  \textcolor{exAction}{\texttt{go to microwave 1}}\\ \textcolor{exAction}{\texttt{heat tomato 1 with microwave 1}}\\ \textcolor{exAction}{\texttt{go to fridge 1}}\\ \textcolor{exAction}{\texttt{move tomato 1 to fridge 1}}\\[1pt]
  \qbel{(step 15) ``I am holding tomato 1, now hot after heating it in the microwave. Heating is done; placing it in the fridge remains.''}\\[1pt]
  \textbf{Outcome}\enspace task complete in 17 steps.};
\qarrow{s8}{s9}\qarrow{s9}{s12}\qarrow{s12}{s13}
\end{tikzpicture}
\endgroup}
  \caption{\textbf{Episode of \bmem{} with \modelname{GPT-6-luna}: \emph{put a hot tomato in fridge}.}
  Layout as in Figure~\ref{fig:qual-knife}, with the brown card marking a misstep.
  The skills retrieved at steps 0 and 4 concern cooling and storing lettuce, and only the search pattern of the lettuce skill is kept. The belief at step 12 leaves the hot state unconfirmed and triggers the recovery.}
  \label{fig:qual-tomato}
\end{figure*}

Figures~\ref{fig:qual-knife} and~\ref{fig:qual-tomato} show two successful episodes of \bmem{} with \modelname{GPT-6-luna} on the 140 ALFWorld ID games of Table~\ref{tab:framework}, step by step.
They illustrate how the belief enters the judgments of Section~\ref{sec:method}.

In \emph{put a clean butterknife in countertop}, shown in Figure~\ref{fig:qual-knife}, the queries at steps 6 and 14 both return skills that send the agent to the countertops once the drawers and cabinets have been searched, and the belief decides whether this precondition holds.
At step 6, the belief lists drawers 1--3 as checked, so the adaptation defers the countertops until the remaining drawers are done.
At step 14, the belief lists all seven drawers, and the adaptation judges the countertop search applicable, reading the precondition loosely since no cabinet has been opened.
The current observation at step 14 shows only that drawer 7 is empty, and what differs between the two judgments is the belief.

In \emph{put a hot tomato in fridge}, shown in Figure~\ref{fig:qual-tomato}, the first query returns skills for cooling objects and for storing lettuce, none of which covers heating.
The adaptation rejects the cooling procedures, keeps only the search-and-transfer pattern of the lettuce skill, and inserts the heating step that the task requires, so a skill contributes without being applicable as a whole.
Following this guidance, the agent finds the tomatoes on the dining table at step 4.
At step 8 the agent cools the tomato instead of placing it, and an examine action reveals that it is cold.
The belief at step 10 still records heating as done, but the belief at step 12 revises this and states that the required hot state is not confirmed, which triggers a query.
The adaptation returns the microwave procedure, and the agent reheats the tomato and completes the task.

\section{CLI-Agent Experiment Details}

\begin{table*}[tp]
  \centering
  \scriptsize
  \setlength{\tabcolsep}{4pt}
  \renewcommand{\arraystretch}{1.3}
  \begin{tabular}{@{}>{\raggedright\arraybackslash}p{0.29\textwidth}>{\raggedright\arraybackslash}p{0.31\textwidth}>{\raggedright\arraybackslash}p{0.36\textwidth}@{}}
    \toprule
    \textbf{No skills} \hfill reward 0 & \textbf{Retrieved skills} \hfill reward 0 & \textbf{\bmem{}} \hfill reward 1 \\
    \midrule
    1.~Inspects the workbook with \texttt{openpyxl}.\par
    2.~Writes formulas into \texttt{/root/protein\_expression.xlsx}.\par
    3.~Recalculates a copy with LibreOffice. \texttt{STDEV.S} is rejected, so it switches to \texttt{STDEV}.\par
    4.~Saves the original with formulas only, so no computed values are stored.
    &
    1.~Loads \texttt{document-xlsx}, saying ``I'm using the spreadsheet skill to preserve the workbook's formatting.''\par
    2.~Inspects the workbook. The sheet's outdated instruction text (\texttt{H7:BB16}, \dots) is printed with it.\par
    3.~Sets the output of its script to a new file.\newline \texttt{src=\allowbreak'/root/protein\_expression.xlsx'}\newline \texttt{out=\allowbreak'/root/protein\_\allowbreak expression\_\allowbreak completed.xlsx'}\par
    4.~Also computes Welch $t$-test $p$-values and BH $q$-values, which the task does not ask for.\par
    5.~Checks the new file (``Verified 160 formulas, cached values, \dots\ valid XLSX ZIP''), and a LibreOffice recalculation shows no discrepancy.\par
    6.~Final message ``Download the completed workbook (protein\_expression\_completed.xlsx)''.
    &
    1.~Loads \texttt{document-xlsx}; the hook inserts the \bmem{} prompt.\par
    2.~\texttt{<belief>} ``The input is \texttt{/root/protein\_expression.xlsx}, an existing workbook that must remain an \texttt{.xlsx} with its formatting intact. I'll use the installed spreadsheet library to add formulas only in the requested Task cells and verify the protein and sample matches.''\par
    \phantom{2.~}\texttt{<skill>} ``Use openpyxl to edit the existing workbook in place, preserve cell styles, and inspect formulas and source ranges before saving. \dots\ verify their references and independently check the underlying calculations.''\par
    3.~``The older instruction text near the top refers to ranges that do not exist in this layout\dots\ the ranges in your request match the yellow cells.''\par
    4.~Writes formulas into the original file.\par
    5.~Recalculates a copy in \texttt{/tmp} with LibreOffice. \texttt{STDEV.S} is rejected, so it switches to \texttt{STDEV}.\par
    6.~Copies the computed values from the recalculated copy into the original sheet XML, keeping its formatting.
    \\
    \midrule
    \textit{Verifier.} ``Only 0/100 cells filled'', and the statistics and fold-change checks fail.
    &
    \textit{Verifier} (reads the original file). ``Only 0/100 cells filled'', and the statistics and fold-change checks fail.
    &
    \textit{Verifier.} All six checks pass.
    \\
    \bottomrule
  \end{tabular}
  \caption{\textbf{Trajectories on \texttt{protein-expression-analysis} with \modelname{GPT-6-sol}.}
  Each column lists the main steps of one run under the indicated condition, in order.
  The verifier opens \texttt{/root/protein\_expression.xlsx} and reads only stored formula values.
  With the retrieved skills alone, the agent computes correct values but writes them to a new file.
  Under \bmem{}, the agent loads the same skill, identifies the existing workbook as the file to modify, edits it in place, and stores the computed values.}
  \label{tab:codex-case-artifact}

  \vspace{10pt}
  \centering
  \scriptsize
  \setlength{\tabcolsep}{4pt}
  \renewcommand{\arraystretch}{1.3}
  \begin{tabular}{@{}>{\raggedright\arraybackslash}p{0.29\textwidth}>{\raggedright\arraybackslash}p{0.31\textwidth}>{\raggedright\arraybackslash}p{0.36\textwidth}@{}}
    \toprule
    \textbf{No skills} \hfill reward 0 & \textbf{Retrieved skills} \hfill reward 0 & \textbf{\bmem{}} \hfill reward 1 \\
    \midrule
    1.~Inspects the failed build logs and the repository.\par
    2.~``The reactor build resolves each module against an old published parent (\texttt{auto-parent:3}), whose \texttt{tools.jar} dependency points to a file that does not exist on this JDK 11 environment.''\par
    3.~Points the modules at the repository's parent, then excludes \texttt{com.sun:tools} from \texttt{compile-testing}.\par
    4.~Final message reports that the \texttt{com.sun:tools} exclusions are applied.
    &
    1.~Loads \texttt{build-fix}, saying ``I'm applying the build-fix workflow for this Java repository.''\par
    2.~``This checkout targets Java 6 and uses an old compiler setup that expects \texttt{tools.jar}, which JDK 11 no longer ships.''\par
    3.~Writes a Maven compatibility patch for JDK 11.\par
    4.~Final message ``The Maven build configuration was updated to work with JDK 11.''
    &
    1.~Loads \texttt{java-best-practices-debug-analyzer}; the hook inserts the \bmem{} prompt.\par
    2.~\texttt{<belief>} ``Environment: one Maven multi-module Java repository at \texttt{/home/travis/build/failed/google/auto}, with source/build files and Git metadata\dots\ exact toolchain versions and failure are not yet checked. Task: diagnose the build failure, save analysis and a fix plan to \texttt{failed\_reasons.txt}, create standard git/GNU unified diff files in the repository, then apply those diffs.''\par
    \phantom{2.~}\texttt{<skill>} ``Useful guidance: establish the failure type from actual Maven output, identify whether it originates in source or configuration, inspect the implicated files and dependency/toolchain setup, then make a targeted fix. The skill's runtime stack-trace procedures do not apply unless Maven output contains one.''\par
    3.~Points the modules at the checked-out parent. When the build still fails on \texttt{com.sun:tools} under JDK 11, it excludes that dependency.\par
    4.~Lists the installed JDKs (\texttt{ls /usr/lib/jvm}) and rebuilds with JDK 7.\par
    5.~``The JDK 7 run exposed a bad part of my compatibility change\dots\ excluding \texttt{tools.jar} breaks the legacy compile-testing library \dots\ this repository's CI is explicitly JDK 7.'' Removes the exclusions.\par
    6.~Final message reports that the functional integration test ``imports Guava's \texttt{MoreObjects} without declaring Guava directly. I added Guava 18.0 as a test dependency.''
    \\
    \midrule
    \textit{Verifier.} ``Build failed in the passed job.''
    &
    \textit{Verifier.} ``Build failed in the passed job.''
    &
    \textit{Verifier.} The build passes.
    \\
    \bottomrule
  \end{tabular}
  \caption{\textbf{Trajectories on \texttt{fix-build-google-auto} with \modelname{GPT-6-luna}.}
  Each column lists the main steps of one run under the indicated condition, in order.
  The verifier rebuilds the repository with the project's original build script, which selects JDK 7.
  Without skills and with the retrieved skills alone, the agent adapts the build to the default JDK 11 of the container.
  Under \bmem{}, the belief marks the toolchain as unverified, and the agent later rebuilds with JDK 7 and repairs the configuration that fails there.
  The two skill conditions had the same five skills available but loaded different ones.}
  \label{tab:codex-case-env}
\end{table*}

\label{app:codex}
This appendix details the setting of Section~\ref{sec:cua} and examines two tasks in which \bmem{} succeeds while the retrieved skills alone fail.

\subsection{Setting}
\label{sec:codex-setting}
We follow the most realistic skill-usage setting of \citet{liu2026well}, which removes two idealizations of SkillsBench \citep{li2026skillsbench}.
Instead of receiving hand-written skills, the agent retrieves skills from a pool of 34k skills collected from public repositories, and the hand-written skills are excluded from this pool, so the retrieved skills only partially match each task.
For each task, we use the five skills retrieved in the original study, so all conditions receive the same skills and differ only in how they use them.
The 84 tasks span office work, natural science, software engineering, and cybersecurity, and each returns a verifier reward between 0 and 1.
We use Codex CLI v0.155.1, run non-interactively via \texttt{codex exec} within the Harbor v0.23.0 harness with its default Codex agent and no extra arguments.
Codex lists the names and descriptions of the available skills and decides on its own when to load one.
When the agent loads a skill file, a Codex \texttt{PostToolUse} hook inserts the \bmem{} instruction, which asks the agent to state its belief about the environment and the task, adapt the retrieved skills to this belief into a single skill or decide that none applies, and continue by following that skill.

\subsection{Case Studies}
\label{sec:codex-contrast}
Retrieved skills are not tailored to the agent's current situation, so applying them in a CLI task requires the agent to establish two things itself, namely its current file structure and progress, and whether its development environment matches the one in which the result is checked.
Tables~\ref{tab:codex-case-artifact} and~\ref{tab:codex-case-env} trace one task for each.
In \texttt{protein-expression-analysis}, the agent must fill formulas into an existing workbook that the verifier then reads, but the retrieved spreadsheet skill creates and saves a new workbook; following it, \modelname{GPT-6-sol} computes every value correctly yet writes the results to a new file.
With \bmem{}, the belief states that the input is an existing workbook whose format must be kept, so the agent adapts the skill to edit that file in place and also notices that the sheet's instruction text refers to outdated cell ranges.
In \texttt{fix-build-google-auto}, the verifier rebuilds the project with JDK 7 while the container defaults to JDK 11, and none of the retrieved skills says which toolchain the build is checked with; with these skills alone, \modelname{GPT-6-luna} adapts the build to JDK 11 and fails.
With \bmem{}, the belief marks the toolchain as unverified, so the adapted skill keeps the step of inspecting the toolchain setup, and the agent rebuilds with JDK 7, removes its JDK 11 workaround, and adds the missing test dependency.
In both tables, each step is an agent message or a key command, shortened, with quoted text verbatim, and within a task all three runs use the same model and the same five retrieved skills.

\section{Use of AI Assistants}
\label{sec:ai-use}
We used AI assistants in three limited ways.
For writing, they were used only to improve the language of text drafted by the authors, such as grammar and spell checking.
For coding, they assisted with implementation throughout the project, including the experiment code, analysis scripts, and figure generation.
For literature search, they were used to recommend potentially related work, and every cited paper was checked and selected by the authors.
All research ideas, experimental designs, and claims are those of the authors, who take full responsibility for the content of this paper.

\raggedbottom
\section{\bmem{} Prompts}
\label{sec:prompts}
This appendix lists the prompts of \bmem{} used in the experiments of Section~\ref{sec:experiments}, reproduced verbatim and grouped by benchmark.
Bracketed labels in italics mark the parts of each prompt and are not part of the prompt text.
Placeholders in braces are filled in at run time.
The \bmem{} w/o adaptation and w/o belief conditioning variants use the same prompts; the latter sets the belief field of the adaptation prompt to ``(not provided)''.

\paragraph{Policy prompts.}
Every decision turn renders the current observation with the \texttt{verl-agent} template of the environment; the first step uses the variant without history.
The history holds the two most recent turns, and each turn also records the belief, the query, and the returned guidance of that step.
The \bmem{} decision-turn instruction is appended to the template.

\paragraph{Skill adaptation prompts.}
The adaptation call is a separate call with its own system and user messages.
It receives the task, the current observation, the admissible actions, the belief, and the retrieved skills, and returns an assessment followed by the guidance; only the guidance is inserted into the agent's context.
The user message is the same in both environments, and the system messages differ only in their description of utility.

\paragraph{Codex hook prompt.}
In the CLI-agent experiment, a Codex \texttt{PostToolUse} hook inserts the hook prompt into the agent's context when the agent loads a skill file.

\begin{promptbox}{\bmem{} Prompt in ALFWorld}
\promptpart{Observation template}
You are an expert agent operating in the ALFRED Embodied Environment. Your task is to: \{task\_description\}\\
Prior to this step, you have already taken \{step\_count\} step(s). Below are the most recent \{history\_length\} observations and the corresponding actions you took: \{action\_history\}\\
You are now at step \{current\_step\} and your current observation is: \{current\_observation\}\\
Your admissible actions of the current situation are: {[}\{admissible\_actions\}{]}.

Now it's your turn to take an action.\\
You should first reason step-by-step about the current situation. This reasoning process MUST be enclosed within <think> </think> tags.\\
Once you've finished your reasoning, you should choose an admissible action for current step and present it within <action> </action> tags.
\promptpart{\bmem{} decision-turn instruction}
Before reasoning, write your belief about the current situation inside <belief> </belief> in at most four short sentences: (1) what you are holding and the state of the target object; (2) what is already done and what remains; (3) which places you have checked, plus any attempt that failed or a guess you have not verified; (4) the plan you are following from retrieved memories, if any: the remaining procedure steps and the places still worth trying. Replace your previous belief instead of copying it, and do not restate the room layout or the task. Do not turn "it did not work this time" into "it never works".\\
After the belief, either reason inside <think> </think> and give exactly one admissible action inside <action> </action>, or, if you need past experience about a procedure or its preconditions, output exactly one short search query inside <query> and </query> instead of think and action. Never output both a query and an action in the same response.
\end{promptbox}

\begin{promptbox}{\bmem{} Skill Adaptation Prompt in ALFWorld}
\promptpart{System message}
You help an agent use memories retrieved from its past experience. You will see the agent's task, its current situation, the actions it can take now, its current belief, and several retrieved memories.\\
For each memory, judge its applicability (is it compatible with the agent's current belief and situation?) and its utility (how should it be applied now to make a better decision?). Based on these judgments, reconstruct the memories into guidance for the current situation. If nothing is worth passing on, output exactly <EMPTY> as the guidance.
\promptpart{User message}
Task:\\
\{task\}

Current situation:\\
\{s\_curr\}

Available actions:\\
\{admissible\}

Agent's current belief:\\
\{belief\}

Retrieved memories:\\
\{memories\}

Answer in exactly this format:\\
<assessment>for each memory: its applicability and utility</assessment>\\
<guidance>the reconstructed guidance, or exactly <EMPTY></guidance>
\end{promptbox}

\begin{promptbox}{\bmem{} Prompt in WebShop}
\promptpart{Observation template}
You are an expert autonomous agent operating in the WebShop e-commerce environment.\\
Your task is to: \{task\_description\}.\\
Prior to this step, you have already taken \{step\_count\} step(s). Below are the most recent \{history\_length\} observations and the corresponding actions you took: \{action\_history\}\\
You are now at step \{current\_step\} and your current observation is: \{current\_observation\}.\\
Your admissible actions of the current situation are:\\
{[}\\
\{available\_actions\}\\
{]}.

Now it's your turn to take one action for the current step.\\
You should first reason step-by-step about the current situation, then think carefully which admissible action best advances the shopping goal. This reasoning process MUST be enclosed within <think> </think> tags.\\
Once you've finished your reasoning, you should choose an admissible action for current step and present it within <action> </action> tags.
\promptpart{\bmem{} decision-turn instruction}
Before reasoning, write your belief about the current situation inside <belief> </belief> in at most four short sentences: (1) which requirements of the instruction (product type, attributes, options such as size or color, price limit) the current or best candidate product satisfies, and which are still unverified; (2) what is already done (searched, product opened, options selected) and what remains before buying; (3) which searches or products you have already tried and why they were rejected, plus any guess you have not verified; (4) the plan you are following from retrieved memories, if any: the remaining steps and the candidates still worth trying. Replace your previous belief instead of copying it, and do not restate the instruction or the page contents. Do not turn "it did not work this time" into "it never works".\\
After the belief, either reason inside <think> </think> and give exactly one admissible action inside <action> </action>, or, if you need past experience about how to search, choose, or verify a product, output exactly one short search query inside <query> and </query> instead of think and action. Never output both a query and an action in the same response.
\end{promptbox}

\begin{promptbox}{\bmem{} Skill Adaptation Prompt in WebShop}
\promptpart{System message}
You help an agent use memories retrieved from its past experience. You will see the agent's task, its current situation, the actions it can take now, its current belief, and several retrieved memories.\\
For each memory, judge its applicability (is it compatible with the agent's current belief and situation?) and its utility (how should it be applied now to make a better decision? A memory about another kind of product or another request still carries a procedure that transfers: take its steps for the current page and the steps that follow, filled in with this request's own values). Based on these judgments, reconstruct the memories into guidance for the current situation, staying with what the retrieved memories say rather than your own judgment of what the agent should do. Do not invent steps or checks that no memory states. If nothing is worth passing on, output exactly <EMPTY> as the guidance.
\promptpart{User message}
Task:\\
\{task\}

Current situation:\\
\{s\_curr\}

Available actions:\\
\{admissible\}

Agent's current belief:\\
\{belief\}

Retrieved memories:\\
\{memories\}

Answer in exactly this format:\\
<assessment>for each memory: its applicability and utility</assessment>\\
<guidance>the reconstructed guidance, or exactly <EMPTY></guidance>
\end{promptbox}

\begin{promptbox}{\bmem{} Prompt in Codex}
You have just loaded a skill. Before using it:\\
1. Write your belief inside <belief></belief>: (1) the environment you have been given: input files and their formats, tools and libraries with the versions you have checked (check now if you have not); (2) the task you must do: what to produce, in what format, and its requirements.\\
2. Using the retrieved skills (all listed in your skills section; read any others that may be relevant) and this belief, judge which parts are compatible with your belief and useful now, and reconstruct them into one final skill for the current situation inside <skill></skill>. Keep the skills' stated mechanics even when they differ from common habits, and do not invent mechanics they do not state. If nothing applies, write <skill><EMPTY></skill>.\\
3. Then continue the task following your reconstructed skill.
\end{promptbox}

\end{document}